\pdfoutput=1
\documentclass[11pt]{article}

\usepackage[letterpaper,margin=1in]{geometry}
\usepackage{times}
\usepackage[authoryear,round]{natbib}

\usepackage[utf8]{inputenc}
\usepackage[T1]{fontenc}
\usepackage{amsmath}
\usepackage{amssymb}
\usepackage{graphicx}
\usepackage{booktabs}
\usepackage{multirow}
\usepackage{array}
\usepackage{enumitem}
\usepackage{ragged2e}
\usepackage{xcolor}
\usepackage{microtype}
\usepackage{url}
\usepackage[colorlinks=true,linkcolor=blue!50!black,citecolor=blue!50!black,urlcolor=blue!60!black,hypertexnames=false,pdftitle={Selection Regret: Validating Automatic Evaluators for Robot Policies},pdfauthor={Dongda Li and Senem Velipasalar}]{hyperref}
\usepackage{xurl}
\newcommand{\stk}[2]{\begin{tabular}[c]{@{}c@{}}#1\\#2\end{tabular}}

\newcolumntype{R}{>{\RaggedRight\arraybackslash}p{0.30\textwidth}}

\title{Selection Regret: Validating Automatic Evaluators for Robot Policies}

\author{Dongda Li \qquad Senem Velipasalar \\[4pt]
Department of Electrical Engineering and Computer Science \\
Syracuse University, Syracuse, NY 13244, USA \\
\texttt{dli160@syr.edu}, \texttt{svelipas@syr.edu}}
\date{}

\begin{document}

\maketitle

\begin{abstract}
Automatic evaluators choose which robot policy to deploy, yet they are
validated by rank correlation with real-robot success over three to eight
policies. A rank correlation does not say whether the evaluator's top pick is
the best policy or what a wrong pick costs. We introduce a decision-level
audit. It reports the pick, its \emph{selection regret} (how much worse the
pick is than the best policy under a human reference), and the uncertainty of
both the regret and the reference. We apply it to eight open-weight evaluator
configurations on two real-robot benchmarks. On ArmnetBench, two evaluators
whose rank-correlation intervals overlap ($+0.52$ and $+0.43$) pick the winner
and a policy 12.5 success points worse. Neither correlation is significant
under an exact permutation test, and counting suboptimal rollouts as successes
swaps them and keeps both picks. A scorer that prefers
shorter clips detects success better than every evaluator, yet its pick costs
18.2 points. On RoboArena, we use double-blind human comparisons over 5{,}106
episodes of seven policies. Every evaluator with a positive rank
correlation picks the reference winner or a near-tied runner-up when it sees
the exterior camera, so these picks cost little. Of 36
published evaluator--reality correlations over four or more policies, 25
cannot rule out zero. Each finding rests on one benchmark, and the RoboArena
cost analyses are exploratory. We release the code, the human reference, and
a report-card script at \url{https://github.com/dongdongbh/selection-regret}.
\end{abstract}

\section{Introduction}
\label{sec:intro}

Testing a robot policy on real hardware is slow and expensive. Automatic
evaluators offer an alternative. Reward models
and vision-language model (VLM)-based judges score episode videos, and world
models or real-to-sim simulators run episodes without a robot. Eleven such
systems for choosing which policy to deploy appeared within
thirteen months
\citep{worldeval,worldgym,ctrlworld,robotarenainf,polaris,sc3eval,roboworld,dworldeval,pilworld,gigaworld,roboreward}.
We audit the decision these evaluators support, namely the policy each would
deploy and what that pick costs. The cost, its selection regret, is how much
worse the pick is than the best policy.

\begin{figure}[t]
\begin{center}
\includegraphics[width=\linewidth]{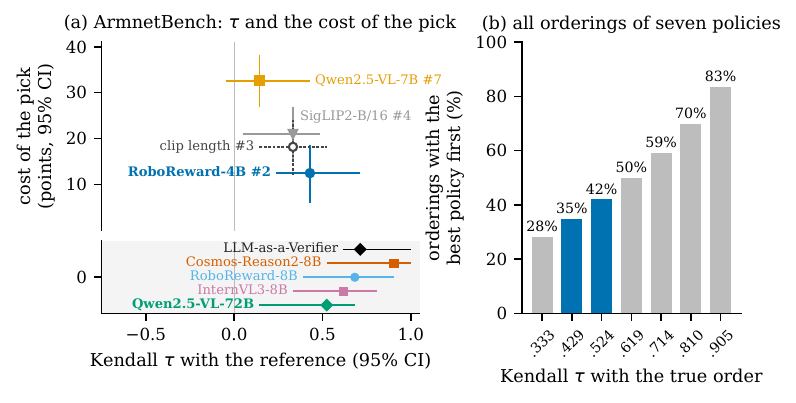}
\end{center}
\caption{Rank correlation does not show the cost of a pick. (a) ArmnetBench:
each evaluator's $\tau$ with the reference against the cost of its full-data
pick (frozen-choice regret, in success points), with 95\% intervals. \#$k$ is
the reference rank of the pick, and the lower strip holds the five evaluators
that pick the winner (cost 0). Qwen2.5-VL-72B and RoboReward-4B have
overlapping $\tau$ intervals, yet only RoboReward-4B's pick costs 12.5 points.
The hollow point is a scorer that prefers shorter clips
(Section~\ref{sec:armnet}). (b) Among all 5{,}040 orderings of seven
policies, the share at each $\tau$ that puts the best policy first. Blue bars
mark the $\tau$ values of RoboReward-4B and Qwen2.5-VL-72B
(Table~\ref{tab:taucount}, Appendix~\ref{app:armnet}).}
\label{fig:teaser}
\end{figure}

Most automatic evaluators are validated by rank correlation with real
outcomes, such as success rates measured on real robots, over three to eight
policies or checkpoints (saved training snapshots). A common rank correlation
is Kendall's $\tau$ \citep{kendall}, which measures the share of policy pairs the evaluator
orders correctly minus the share it orders wrongly, from $-1$ to $+1$. What is
deployed is the evaluator's top-ranked policy. A high rank correlation does
not say whether that policy is the best, a close second, or a poor one.
Seven policies form 21 pairs. Swapping the top two makes one pair wrong
and keeps 20 right, so $\tau=(20-1)/21=0.905$. Swapping the bottom two gives
the same $\tau$ and leaves the pick unchanged, so only the first swap has a
cost. Among all orderings of seven policies, the best policy comes first in
83\% of those at $\tau=+0.905$ and in 35\% of those at $\tau=+0.429$
(Figure~\ref{fig:teaser}b).

Three facts make the pick hard to judge. First, the published
correlations rest on few policies. We compiled all 82 correlations between
evaluator scores and real outcomes reported in nine evaluator papers
\citep{worldeval,worldgym,polaris,sc3eval,roboworld,dworldeval,pilworld,gigaworld,simrealrecipe}.
Of the 36 computed across four or more independent policies, 25 cannot rule
out a correlation of zero (Appendix~\ref{app:b1}).
One study supplies 22 of the 36, and without it 5 of
the remaining 14 intervals contain zero. These intervals concern
generalization to new policies and say nothing about the order of the
candidates each paper tested.
Second, the best policy is uncertain when the top policies are close. Our
\emph{human reference} is the policy ranking fitted to double-blind pairwise
human comparisons from RoboArena \citep{roboarena}, and the \emph{reference
winner} is the policy it ranks first. The winner is preferred to the second
policy with a fitted probability of only 0.544. Third, the best policy depends on
whose judgments count. A \emph{rater} is one person who judged comparisons,
and a \emph{site} is one laboratory that ran the robot. RoboArena's
comparisons come from 44 raters at 12 sites. One rater made 54\% of the
2{,}553 comparisons behind our reference (each comparison, or
\emph{session}, pits two policies on one task).

We therefore test the evaluators' decisions directly on recorded robot trials. For each evaluator, we ask four questions: (i) which policy it picks; (ii) how much worse that pick is than the reference winner, its \emph{selection regret} (the gap between the two policies' fitted strengths or success rates); (iii) how stable the pick is when the data is resampled; and (iv) whether these answers hold for another population of human raters, another set of candidate policies, and sessions the evaluator did not see. We score 5{,}106 RoboArena episodes
(single task attempts) of seven policies for the DROID robot arm
\citep{droid} with eight open-weight evaluator configurations: two
reward models, four VLM judges, LLM-as-a-Verifier, which reads token
probabilities, and an instruction--frame similarity score. Every evaluator
sees the same episodes from the same camera, and one procedure turns each
evaluator's scores into a ranking. On RoboArena we also audit one proprietary
API judge. A second benchmark, ArmnetBench \citep{armnetbench}, has 2{,}518
operator-labeled rollouts of seven policies on low-cost robot arms, and its
winner leads by 12.5 success points. To our knowledge, this is the first decision-level audit that compares eight
evaluators under identical inputs against one human reference.

These analyses support four conclusions:
\begin{enumerate}[label=(\roman*),leftmargin=*,itemsep=1pt,topsep=2pt]
\item \emph{The value of $\tau$ does not show which picks are safe or
what a miss costs.} On ArmnetBench, five of the eight open-weight evaluators
pick the winner (Figure~\ref{fig:teaser}a).
Qwen2.5-VL-72B ($\tau=+0.524$, 95\% interval $[+0.143,+0.683]$) picks it,
while \mbox{RoboReward-4B} ($+0.429$ $[+0.238,+0.714]$) loses 12.5 success
points. When suboptimal rollouts also count as successes, the two $\tau$
values swap and both picks stay, and an exact permutation test separates
neither $\tau$ from a random ranking. A scorer that prefers shorter clips
detects success better than every evaluator, yet its pick costs 18.2
points.
\item \emph{The audit shows when a miss costs little.} On RoboArena, with
the exterior camera, every evaluator with positive $\tau$ picks the reference
winner or the runner-up. Because the two are nearly tied, the runner-up costs
0.18 of reference log-strength (95\% interval $[0.00, 0.38]$). The same near
tie keeps our data from telling these evaluators apart.
\item \emph{A reversed ranking has a large cost.} SigLIP2-B/16 ranks the
RoboArena policies almost in reverse and picks the worst one. Its
regret stays large even where its $\tau$ interval contains zero.
\item \emph{The best policy depends on whose preferences count and which
policies compete.} If each lab counts equally, instead of letting the
busiest human rater dominate, a different policy becomes the reference winner
(the one ranked fourth in the pooled ranking). When a newer, stronger policy
is added to the candidates, two evaluators that had picked the best policy,
Qwen2.5-VL-72B and LLM-as-a-Verifier, keep picking the old one and miss the
new best.
\end{enumerate}

Together with the findings above, this work makes three contributions:
\begin{enumerate}[leftmargin=*,itemsep=1pt,topsep=2pt]
\item \textbf{A decision-level audit for automatic evaluators.} It
validates an evaluator by the decision it supports.
It measures the cost of the pick with its uncertainty, the
uncertainty of the reference, and how stable the pick is, each against
a named reference population and candidate set. It checks these measures
on held-out sessions, reweighted populations, and larger
candidate sets.
\item \textbf{An empirical study of published validations and of eight
evaluators.} We reconstruct all 82 published evaluator--reality correlations
and audit eight open-weight evaluator configurations
on RoboArena and ArmnetBench, which yields the conclusions above.
We also show that the audit applies to a simulator's published results
(Appendix~\ref{app:simpler}).
Equally valid implementation changes alter up to a
quarter of an evaluator's verdicts but move its selection far less.
\item \textbf{An open benchmark and toolkit for decision-level evaluation.} We
release the frozen human reference with its bootstrap draws, per-episode
scores and raw outputs of all eight configurations, the literature
reconstruction, and the full audit suite. A
report-card tool turns any new evaluator's per-episode scores into the
complete audit with one command on a CPU (Appendix~\ref{app:artifacts}).
\end{enumerate}

\section{Related work}
\label{sec:related}

\textbf{Automatic evaluators for robot policies.} Automatic evaluators that
score robot behavior without a real robot fall into three categories: (1)~\emph{World models} generate the episode, and human
raters or a model judge success
\citep{worldeval,worldgym,ctrlworld,sc3eval,roboworld,dworldeval,pilworld,gigaworld};
(2)~\emph{Reward models} score a real episode directly
\citep{roboreward,trustroboreward}; (3)~\emph{Language models and VLMs} are
prompted as judges \citep{mtbench}, read a continuous score from token
probabilities \citep{llmv2026}, or supply a similarity reward
\citep{vlmrm,roboclip}. R2S-Eval \citep{r2seval} has VLMs compare pairs of
episodes and combines their preferences with the Bradley--Terry model, which
fits one strength per policy from pairwise wins. We use the same model to turn
each evaluator's scores into a ranking.
Most of
these systems are validated by correlation with real outcomes, and we test the policy choice that such correlations are meant to
support.

\textbf{Human ground truth.} RoboArena \citep{roboarena} runs distributed
double-blind A/B evaluation on DROID \citep{droid} and releases the raw
comparisons, and ArmnetBench \citep{armnetbench} adds a second human-scored
dataset. \citet{badbehavior} test three reward models against RoboArena human
labels at the level of trajectory pairs. We move the audit to the level of
policy selection and ask whose preferences the human reference encodes.

\textbf{Auditing evaluators.} In language modeling, LLM judges show documented
biases \citep{selfpreference,positionbias} and face a proven limit as
substitutes for human labels \citep{judgelimits}. Audits in adjacent areas
report substantial disagreement between evaluators and humans
\citep{toolaudit}. Numerical nondeterminism, meaning run-to-run differences in
floating-point results, also changes LLM outputs
\citep{llmnondeterminism,defeatingnondeterminism}, most of all for long
reasoning chains \citep{llmnondeterminism}.
Embodied evaluators inherit these issues and add video decoding and frame
sampling.
Appendix~\ref{app:related_ext} discusses further related
work.

\textbf{Simulation-based evaluation.} SIMPLER \citep{simpler} evaluates
the same policies in simulation and on real robots, and its Mean Maximum Rank
Violation (MMRV) weights each rank error by the real performance gap of the
misordered pair. Selection regret is the one gap a deployer pays, and we add
its uncertainty. SureSim \citep{suresim} combines many simulated trials with a
few real ones to provide confidence intervals on real performance. Simulators and
world models such as WorldGym \citep{worldgym} generate their own episodes, so
they cannot be scored on our recorded trials, but the report card applies to
their per-policy outputs (Appendix~\ref{app:simpler}).

\section{Auditing policy selection}
\label{sec:method}

An automatic evaluator is useful to a practitioner when the policy it
picks costs little against the policy the human raters would pick. We
therefore audit that decision and its cost.

\subsection{The reference ranking and its population}
\label{sec:frozen}

We use the RoboArena data dump \citep{roboarena}, which contains 3{,}284
double-blind pairwise comparisons over 9{,}589 episodes from 15 policies on the
DROID platform \citep{droid}. Seven policies have at least 600 episodes each,
one policy ($\pi_{0.5}$) has 564, and the remaining seven have at most
60. Our human reference is fitted to the 2{,}553 sessions in which both compared
policies belong to the seven with at least 600 episodes, a total of 5{,}106
episodes. All seven are vision-language-action models (VLMs that output robot
actions) fine-tuned on DROID.
\enlargethispage{\baselineskip}
Two start from the robot model $\pi_0$ \citep{pizero}. One of them,
$\pi_0$-FAST, decodes actions as FAST tokens (compressed discrete action
codes) \citep{fast}, and the other, $\pi_0$, by flow matching. The other
five start from PaliGemma (PG) and differ only in how they encode actions.
The encoding names each one: PG-diffusion, PG-FSQ (finite scalar quantization), PG-FAST-DROID
and PG-FAST+ (FAST tokens from a tokenizer trained on DROID and from the
universal FAST+ tokenizer), and PG-binning (Appendix~\ref{app:human}).

A Bradley--Terry model \citep{bradleyterry} turns pairwise wins into one
strength per policy. Each policy $i$ gets a log-strength $\theta_i$, and
$i$ is preferred to $j$ with probability $1/(1+e^{-(\theta_i-\theta_j)})$. Ties count as
half-wins. We fit it to the reference sessions and froze it before any
evaluator ran.
It ranks $\pi_0$-FAST first and PG-diffusion second. PG-FSQ,
PG-FAST-DROID, PG-FAST+, and $\pi_0$ follow, and PG-binning is last, far
below the rest.

\textbf{The population behind the reference.} The human reference reflects the
preferences of the RoboArena raters, on their mix of tasks, and these raters
are not equally represented. One rater at one site supplies 1{,}370 of the
2{,}553 sessions (53.7\%). That rater, that site, and that site's tasks always
occur together, so their effects cannot be separated.
Counting raters or sites equally changes which policy ranks first
(Section~\ref{sec:population}). A claim of agreement with the human ranking
must therefore name the raters and the weighting.

We check each decision-level result in two ways. The first keeps the pooled
reference and measures uncertainty with a bootstrap, which redraws the data
many times, with replacement, to show how stable a result is. We run it with
three \emph{resampling units}, redrawing sessions, raters, or sites. The
second changes the human reference itself with three \emph{reweighted targets},
which count every site equally, count every rater equally, or drop the rater
who dominates the pool (the \emph{dominant contributor}). These
targets can change which policy counts as best (Appendix~\ref{app:a3new}).

\textbf{A second benchmark.} ArmnetBench \citep{armnetbench} adds a reference
with a clear winner. We use its 2{,}518 benchmark rollouts of seven policies
($\pi_{0.5}$, $\pi_0$, GR00T N1.7, Diffusion, ACT, MolmoAct 2, and SmolVLA)
on 12 tasks with low-cost robot arms, and the on-site operator labels each
rollout. The reference is each policy's pooled strict success rate. $\pi_{0.5}$
leads with 47.6\% strict success, 12.5 points ahead of $\pi_0$, and is the
sole winner in 9{,}998 of 10{,}000 draws. Initial states are
sampled independently per policy, so there are no paired sessions, and each
evaluator ranks the policies by its mean score. A sensitivity reference also
counts suboptimal rollouts as successes.

\textbf{Protocol.} We registered the policy set, the aggregation, six
hypotheses, and the decision rules before we scored the full set of episodes
(Appendix~\ref{app:prereg}). Registering means fixing the analysis plan
before seeing the data. Winner agreement and regret, our main
decision-level measures, were added after the registered analysis, so they are
exploratory on RoboArena. The ArmnetBench rules were fixed before any score
existed, except the cost rule, which we set after the first readout.
Table~\ref{tab:claimstatus} in Appendix~\ref{app:prereg} gives the registration status
of every result.

\subsection{Measures of an evaluator's choice}
\label{sec:measures}

Each evaluator scores every episode. Within a session, its \emph{induced
preference} is the episode it scores higher, and equal scores tie. The same
Bradley--Terry code turns these preferences into the evaluator's ranking. We measure three quantities with a
paired bootstrap of 10{,}000 draws, which redraws the same sessions for the
evaluator and the human reference. Each 95\% percentile interval is the middle 95\%
of the draws. \emph{Rank agreement} is Kendall's $\tau$ \citep{kendall}. With
seven policies, $\tau$ can move only in steps of $0.095$. An exact permutation
test compares $\tau$ with all orderings of the policies, and its one-sided
$p$ is the share of orderings with at least that $\tau$. In one bootstrap draw (marked ${}^{*}$),
let $\hat\theta^{*}_{E,i}$ and $\hat\theta^{*}_{H,i}$ be the log-strengths of
policy $i$ fit to the evaluator ($E$) and to the human reference ($H$), and let
$i^{*}_{E}=\arg\max_i\hat\theta^{*}_{E,i}$ and
$i^{*}_{H}=\arg\max_i\hat\theta^{*}_{H,i}$ be their top policies. Then
\setlength{\abovedisplayskip}{3pt}\setlength{\belowdisplayskip}{3pt}
\begin{equation}
\mathrm{WA}=\Pr\nolimits_{*}\big[\,i^{*}_{E}=i^{*}_{H}\,\big],
\qquad
R^{*}=\hat\theta^{*}_{H,i^{*}_{H}}-\hat\theta^{*}_{H,i^{*}_{E}},
\label{eq:wa}
\end{equation}
where $\Pr_{*}$ is the share of draws. \emph{Winner agreement}
$\mathrm{WA}$ is how often the evaluator's top policy is the reference's.
We read it as a diagnostic of how stable the pick is, and regret as the
measure of what the pick costs.
\emph{Selection regret} $R^{*}$ is the reference log-strength given up by
deploying the evaluator's pick instead of the reference's, and it is zero when
they agree. We report its mean and its whole distribution, so we do not have
to choose one tolerance margin. \emph{Frozen-choice regret} fixes $i^{*}_{E}$
at the evaluator's pick from all the data, the single policy a
practitioner would deploy. \emph{Held-out regret} fits
$\hat\theta_{H}$ on sessions the selection did not use, so the pick is not
scored on the data that chose it. Regret also has a direct reading as a probability. At regret
$\Delta$, the reference model predicts that its winner is preferred to the evaluator's
pick in a head-to-head comparison with probability $1/(1+e^{-\Delta})$, for
example 0.55 at $\Delta=0.2$. Neither
measure is a calibrated probability of choosing the population-best policy in
a future evaluation, and the 10{,}000 draws are not independent experiments.
Bootstrap statements about empirical ranks can be inconsistent near ties
\citep{hallmiller}, so a simulation checks our intervals
(Appendix~\ref{app:full}). On ArmnetBench, regret is the winner's strict
success rate minus the pick's, in percentage points, and the bootstrap
redraws rollouts within each task and policy.

\textbf{Reading the audit.} The audit answers three questions separately:
(i) which policy the evaluator would deploy, given by its frozen full-data
pick; (ii) what that pick costs under the named reference, given by its
frozen-choice regret with its interval; and (iii) how stable the selection
procedure is under resampling, given by winner agreement. When the top
policies are close, a good pick can come from an unstable procedure, so the
three answers stay apart (Appendix~\ref{app:artifacts}).
Table~\ref{tab:questions} lists these and three further questions that
$\tau$ alone does not answer, with the answer on our data.

\begin{table}[t]
\caption{The questions the audit answers beside $\tau$, the measure for each,
and the answer on our data. Regret is in success points on ArmnetBench.}
\label{tab:questions}
\begin{center}
\footnotesize
\setlength{\tabcolsep}{3pt}
\begin{tabular}{>{\raggedright\arraybackslash}p{0.23\linewidth}>{\raggedright\arraybackslash}p{0.215\linewidth}>{\raggedright\arraybackslash}p{0.40\linewidth}l}
\toprule
question & measure & answer on our data & where \\
\midrule
Which policy is deployed, and what does it cost? & frozen pick, frozen-choice regret with 95\% interval & ArmnetBench: at $\tau=+0.524$ the pick is the winner, at $+0.429$ it costs 12.5 $[6.1, 18.7]$ points & Sec.~\ref{sec:armnet} \\
Is the reference itself settled? & win probability of the reference's top two & RoboArena: 0.545 $[0.497, 0.594]$, a near tie; ArmnetBench: one winner in 9{,}998 of 10{,}000 draws & Sec.~\ref{sec:siglip} \\
How stable is the pick? & winner agreement, a diagnostic & RoboArena: 0.159 to 0.795 for the positive-$\tau$ open-weight evaluators, with no difference established & Sec.~\ref{sec:h1} \\
Whose preferences count, and which policies compete? & reweighted targets, a larger candidate set & counting sites or raters equally changes the RoboArena winner, and one added policy makes two evaluators miss the new best & Secs.~\ref{sec:population}, \ref{sec:thresholds} \\
Where does the certainty of $\tau$ come from? & $\tau$ without the far-worst policy & $+0.600$ to $+0.733$, and three of the seven positive-$\tau$ intervals contain zero & App.~\ref{app:thresholds} \\
Is the cost stable where the $\tau$ test is not? & regret under every resampling unit and target & SigLIP2-B/16: $\tau$ interval $[-0.810,+0.048]$ under site resampling, regret 1.7 to 3.1 under five of six & Sec.~\ref{sec:siglip} \\
\bottomrule
\end{tabular}
\end{center}
\end{table}

\subsection{Evaluators and controls}

We audit eight open-weight evaluator configurations that cover the three ways an episode is scored today. Two are reward models, RoboReward-4B and RoboReward-8B
\citep{roboreward}. Three are VLM judges, namely Qwen2.5-VL-7B \citep{qwen25vl}, InternVL3-8B \citep{internvl3}, and
Cosmos-Reason2-8B \citep{cosmosreason2card,cosmosreason}, that use chain-of-thought, which
means they write out their reasoning before they give a score. SigLIP2-B/16 \citep{siglip2} is a
similarity score. It scores an episode by the
mean cosine similarity between the embeddings of the instruction and of each frame. This is a
zero-shot reward (one that needs no training) \citep{vlmrm} and a per-frame
form of RoboCLIP's instruction--video similarity \citep{roboclip}. Two more
configurations complete the eight. Qwen2.5-VL-72B runs the Qwen judge
protocol at 72B scale, and LLM-as-a-Verifier \citep{llmv2026}, run on
Qwen3.5-9B, reads a continuous score from token probabilities. On RoboArena
we also audit one proprietary API judge, Claude Opus 5.5
(Appendix~\ref{app:apijudge}).
Every evaluator scores each episode on its own, from the task instruction
and the video of one exterior camera. This is the right camera when its video is
available (4{,}461 of 5{,}106 episodes) and otherwise the left (645). It never
sees the other episode of the session or the raters' notes.
On ArmnetBench, each evaluator keeps these settings and sees the top camera,
which shows the full scene for every policy.
Appendix~\ref{app:setup} lists the number of frames each model receives.
Because the weights are open, we can fix each checkpoint, library version, and attention kernel (the
GPU routine that computes attention), which proprietary API judges do not
allow.

Four controls accompany every evaluator (Appendix~\ref{app:blind}). The first
is a clean cohort without the episodes in RoboReward's training data
(Section~\ref{sec:overconfidence}). The second changes the readout, the rule
that turns a model's answer into a score. The \emph{expected-value readout}
replaces a judge's one answer from 1 to 5 with the mean of the answers,
weighted by the model's probabilities, so only the readout changes. The third re-runs each evaluator under an \emph{equally valid
configuration}, which changes only a kernel or library version, and the share
of scores that change is its \emph{noise floor}. The fourth consists of blind
and confound runs, which remove the pixels or alter the frames. Finally, the
\emph{human progress score} passes the raters' own per-episode progress scores
through the same pipeline.

\section{Findings}
\label{sec:results}

We first show on ArmnetBench, where one policy clearly leads, that the value
of $\tau$ does not show which pick is costly.
RoboArena then shows how the audit reads a near-tied reference,
how stable each pick is under resampling, and how the reference depends on
its population and candidate set. The last subsection tests label leakage and
implementation changes.

\subsection{Rank correlation and the cost of a pick}
\label{sec:armnet}

On ArmnetBench, the value of $\tau$ does not show which picks are safe
(Figure~\ref{fig:teaser}a). Five of the eight open-weight evaluators pick the
winner $\pi_{0.5}$, and the other three pick policies that succeed 12.5 to
32.6 points less often. The five with the highest $\tau$ pick the winner, but
the $\tau$ intervals of safe and costly picks overlap. Qwen2.5-VL-72B ($\tau=+0.524$ $[+0.143,+0.683]$) picks the winner, whereas
RoboReward-4B ($+0.429$ $[+0.238,+0.714]$) picks $\pi_0$ at a cost of 12.5
$[6.1, 18.7]$ points. The sensitivity reference, which also counts
suboptimal rollouts as successes, swaps their $\tau$ values ($+0.524$ for
RoboReward-4B and $+0.429$ for Qwen2.5-VL-72B), keeps both picks, and leaves
RoboReward-4B's cost at 11.1 $[5.0, 17.3]$ points. An exact permutation test
does not separate either $\tau$ from a random ranking (one-sided $p=0.068$
for Qwen2.5-VL-72B and $0.119$ for RoboReward-4B). The value of $\tau$ thus gives no ground to trust one of these picks over the
other. Figure~\ref{fig:teaser}b shows why a moderate $\tau$ leaves the pick
open. Of all orderings of seven policies at $\tau=+0.429$, 35\% put the best
policy first. SigLIP2-B/16 picks Diffusion at a cost of 21.0 $[15.1, 26.8]$
points ($\tau=+0.333$, $p=0.191$), and Qwen2.5-VL-7B picks SmolVLA, the last
policy, at 32.6 $[26.8, 38.2]$, with a $\tau$ interval that contains zero.
SigLIP2-B/16's cost is established under both cost rules of
Appendix~\ref{app:armnet}. The costs of RoboReward-4B and Qwen2.5-VL-7B are
established under frozen-choice regret, the cost measure of RoboArena, which
we adopted for ArmnetBench after the first readout.

\textbf{Success detection and the pick.} A score that detects success episode
by episode does not show the pick either. AUROC is the chance that a random
successful rollout scores above a random failed one. Successful rollouts are
trimmed at completion, so a scorer that prefers shorter clips reaches AUROC
0.879, above every evaluator (0.453 to 0.823). Its pick, GR00T N1.7, has a
cost of 18.2 $[12.1, 24.3]$ points (Figure~\ref{fig:teaser}a, hollow
marker). RoboReward-4B also separates success from failure better (AUROC
0.667) than four of the five evaluators that pick the winner (0.573 to
0.652). Appendix~\ref{app:armnet} adds scores adjusted for clip length, frame
controls, and checks of the rollout filter.
Appendix~\ref{app:simpler} applies the audit to the published success rates
of the SIMPLER simulator, where the simulator's pick in each task is scored
against the real best policy of that task.

\subsection{Selection against a near-tied reference}
\label{sec:siglip}

Every evaluator was run on all 5{,}106 RoboArena audit episodes. Three evaluators
scored
slightly fewer sessions, so Table~\ref{tab:headline} compares
evaluators on the 2{,}498 sessions that all open-weight configurations scored, the \emph{matched
cohort}. This choice matters for
RoboReward-4B, which picks the reference winner instead of the runner-up on
all 2{,}553 sessions. Results on each evaluator's \emph{own sessions} (all
the sessions it scored), full statistics, and compute are in
Appendix~\ref{app:full}.
On RoboArena, every evaluator with positive $\tau$ picks the reference winner
or the runner-up, and the near tie at the top of the reference keeps the cost
of these picks low.

\begin{table}[t]
\caption{Selection on RoboArena's matched cohort (2{,}498 sessions), session
unit. \emph{Pick}: the evaluator's full-data pick, with its reference rank.
\emph{Frozen regret}: what that pick gives up in reference log-strength,
with 95\% interval. \emph{P(winner pref.)}: the probability that the reference winner is
preferred to the pick, averaged over 10{,}000 resampled selections. $\tau$ with its 95\% paired bootstrap interval.
\emph{Winner agreement} with its nominal double-bootstrap 95\% interval is a
stability diagnostic, and no difference in it between evaluators is
established. Table~\ref{tab:headlinefull} adds every resampling unit and
target. $^{\ast}$API judge, 2{,}496 sessions, no WA interval.}
\label{tab:headline}
\begin{center}
\footnotesize
\setlength{\tabcolsep}{6pt}
\begin{tabular}{llcccc}
\toprule
evaluator & pick (rank) & frozen regret & \stk{P(winner}{pref.)} & $\tau$ [95\% CI] & \stk{winner}{agreement} \\
\midrule
RoboReward-4B & PG-diffusion (2) & 0.182\,{\scriptsize $[0.000, 0.382]$} & 0.533 & $+0.619$\,{\scriptsize $[+0.143,+0.810]$} & 0.325\,{\scriptsize $[0.04,0.87]$} \\
RoboReward-8B & $\pi_0$-FAST (1) & 0.002\,{\scriptsize $[0.000, 0.034]$} & 0.524 & $+0.810$\,{\scriptsize $[+0.238,+0.905]$} & 0.419\,{\scriptsize $[0.07,0.91]$} \\
Qwen2.5-VL-7B & PG-diffusion (2) & 0.182\,{\scriptsize $[0.000, 0.382]$} & 0.530 & $+0.714$\,{\scriptsize $[+0.333,+0.905]$} & 0.299\,{\scriptsize $[0.04,0.88]$} \\
Qwen2.5-VL-72B & $\pi_0$-FAST (1) & 0.002\,{\scriptsize $[0.000, 0.034]$} & 0.516 & $+0.714$\,{\scriptsize $[+0.429,+1.000]$} & 0.573\,{\scriptsize $[0.13,0.94]$} \\
InternVL3-8B & PG-diffusion (2) & 0.182\,{\scriptsize $[0.000, 0.382]$} & 0.539 & $+0.714$\,{\scriptsize $[+0.238,+0.905]$} & 0.169\,{\scriptsize $[0.01,0.77]$} \\
Cosmos-Reason2-8B & PG-diffusion (2) & 0.182\,{\scriptsize $[0.000, 0.382]$} & 0.540 & $+0.619$\,{\scriptsize $[+0.238,+0.905]$} & 0.159\,{\scriptsize $[0.01,0.67]$} \\
LLM-as-a-Verifier & $\pi_0$-FAST (1) & 0.002\,{\scriptsize $[0.000, 0.034]$} & 0.506 & $+0.810$\,{\scriptsize $[+0.429,+1.000]$} & 0.795\,{\scriptsize $[0.20,0.98]$} \\
SigLIP2-B/16 & PG-binning (7) & 3.125\,{\scriptsize $[2.794, 3.493]$} & 0.957 & $-0.714$\,{\scriptsize $[-0.905,-0.238]$} & 0.000\,{\scriptsize $[0.00,0.00]$} \\
Claude Opus 5.5$^{\ast}$ & $\pi_0$-FAST (1) & 0.002\,{\scriptsize $[0.000, 0.036]$} & 0.501 & $+0.905$\,{\scriptsize $[+0.524,+1.000]$} & 0.934 \\
\midrule
\emph{human progress} & $\pi_0$-FAST (1) & 0.002\,{\scriptsize $[0.000, 0.034]$} & 0.500 & $+0.905$\,{\scriptsize $[+0.714,+1.000]$} & 0.967\,{\scriptsize $[0.68,1.00]$} \\
\bottomrule
\end{tabular}
\end{center}
\end{table}

\begin{figure}[t]
\begin{center}
\includegraphics[width=\linewidth]{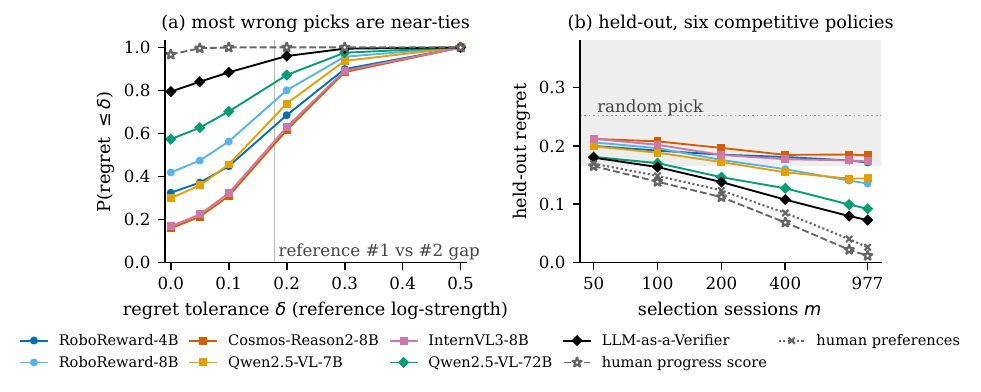}
\end{center}
\caption{(a) Share of bootstrap draws in which the evaluator's pick gives up at
most a tolerance $\delta$ of reference log-strength, session unit, matched cohort. The value at $\delta=0$
is winner agreement. (b) Held-out regret among the six competitive policies
(PG-binning removed): each pick is made on $m$ sessions and scored
against a reference fit on disjoint sessions. The dotted line and band are a
random pick and its nominal 95\% interval. SigLIP2-B/16 is not shown: its share is zero at every $\delta$ in (a), and its held-out regret is 0.28 to 0.44 in (b). The API judge is in Table~\ref{tab:headline}.}
\label{fig:regretagg}
\end{figure}

Regret measures how much each pick costs, whereas winner agreement counts
every wrong pick the same way (Figure~\ref{fig:regretagg}a,
Table~\ref{tab:headline}). With the exterior camera, every open-weight
evaluator with positive $\tau$ picks either the reference winner or the
runner-up, whose log-strength is 0.179 lower. Their mean regret is 0.026 to
0.162 (Table~\ref{tab:headlinefull}). Their pick is within 0.2 of the reference winner in 62\% to 96\% of
draws (Table~\ref{tab:regretcurve}) for the open-weight configurations (99.9\% for the API judge).
Under the reference's own model, the reference winner would be preferred to these
picks with probability 0.506 to 0.540 on average, close to a coin flip. These
evaluators often miss the exact winner but pick a near-tie, because the
reference's first policy is preferred to its second with probability
0.545 $[0.497, 0.594]$ on the matched cohort.

Frozen-choice regret scores the single policy each evaluator would deploy.
RoboReward-8B, Qwen2.5-VL-72B, LLM-as-a-Verifier, and Claude Opus 5.5
pick the winner of the
reference fit on all data, with a frozen-choice regret of 0.002
$[0.000, 0.034]$ (Claude Opus 5.5 $[0.000, 0.036]$).
RoboReward-4B, Cosmos-Reason2-8B, Qwen2.5-VL-7B, and InternVL3-8B pick the runner-up, which
costs 0.18 $[0.00, 0.38]$. The upper end of that interval, 0.38, is a
win probability of 0.59. On held-out regret, the positive-$\tau$
evaluators give up 0.05 to 0.19 over all seven policies, against 0.67 for a
random pick, but most of that margin comes from avoiding the one far-worst
policy. Among the six competitive policies the gain is modest
(Figure~\ref{fig:regretagg}b). With 200 selection sessions they give up 0.14
to 0.20, against 0.25 for a random pick. With the full half of the sessions,
only LLM-as-a-Verifier and Qwen2.5-VL-72B outperform a random pick with an interval that excludes zero. We cannot
establish that any evaluator does worse than a pick made from the raters' own
preferences on the same sessions (Appendix~\ref{app:full}).

SigLIP2-B/16, the basic zero-shot reward of \citet{vlmrm} applied to evaluation,
behaves differently. It ranks the policies in reverse ($\tau=-0.714$) and
picks the reference's last policy in every draw, a regret of 3.12. Its regret
stays between 1.7 and 3.1 under five of the six resampling units and targets,
although its $\tau$ interval under site resampling, $[-0.810,+0.048]$,
contains zero (Appendix~\ref{app:full}).
The confound runs trace the reversal to the later frames (Appendix~\ref{app:blind}).
Other cameras move several picks, with cost changes whose
intervals contain zero, and the wrist view turns SigLIP2-B/16's $\tau$ positive
(Appendix~\ref{app:camera2}).

\subsection{Rank agreement and the stability of the pick}
\label{sec:h1}

\begin{figure}[t]
\begin{center}
\includegraphics[width=\linewidth]{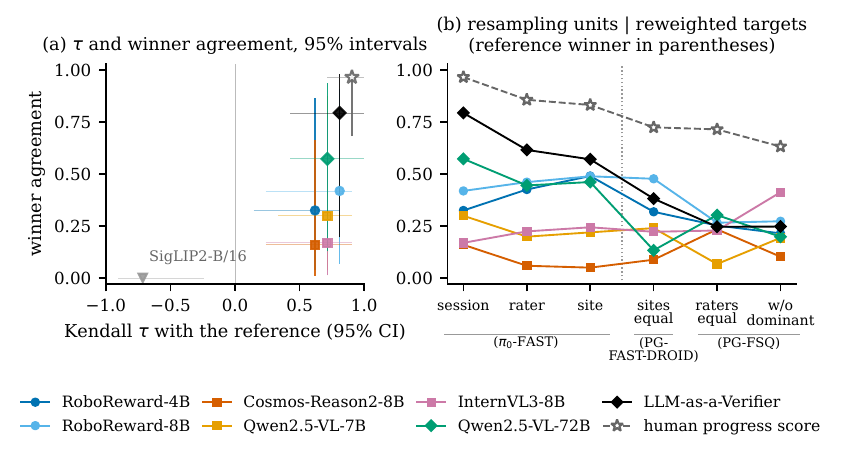}
\end{center}
\caption{(a) $\tau$ against winner agreement, matched cohort, nominal 95\% intervals (winner agreement by double bootstrap). (b) Winner agreement under each
resampling unit and reweighted target. The reference winner (in parentheses) and the
best-agreeing evaluator both change under the targets. Policy names as in
Section~\ref{sec:frozen}. The API judge is in Table~\ref{tab:headline}.}
\label{fig:selection}
\end{figure}

Every evaluator except SigLIP2-B/16 ranks the policies in the human reference's
direction. Their $\tau$ lie between $+0.619$ and $+0.905$, and every interval
excludes zero. A one-sided exact permutation test against a random ranking
also yields $p\le0.035$ for each. The $\tau$ intervals, however, overlap almost
completely, while the evaluators make different choices with different
stability. Qwen2.5-VL-72B and its 7B sibling have the same $\tau$ ($+0.714$)
but pick different policies, as Figure~\ref{fig:teaser}b leads one to expect,
since 59\% of orderings at that $\tau$ put the best policy first. RoboReward-8B and LLM-as-a-Verifier have the same $\tau$ ($+0.810$, paired
difference $\Delta\tau=0.000$ $[-0.190,+0.476]$) and pick the same policy, yet recover the
winner in 0.419 and 0.795 of draws. Among the open-weight configurations
with positive $\tau$,
winner agreement ranges from 0.159 for Cosmos-Reason2-8B to 0.795 for LLM-as-a-Verifier
(Figure~\ref{fig:selection}a), but no difference between them is
established. Each evaluator's own interval is wide (Table~\ref{tab:headline}).
A double bootstrap, which redraws the data again inside each bootstrap draw,
puts the difference between RoboReward-8B and LLM-as-a-Verifier at
$[-0.28,+0.71]$ and between LLM-as-a-Verifier and InternVL3-8B at
$[-0.11,+0.86]$, so both contain zero (Appendix~\ref{app:full}).
A simulation there shows a limit of the audit at our sample size. The audit would almost
never detect an evaluator that aims its errors at the two strongest policies
and so lowers its true winner agreement by 0.1 to 0.2.

Rank agreement and selection also respond differently to the decision rule
(own sessions, Appendix~\ref{app:ev}). Mean-score aggregation lowers
$\tau$ for most positive-$\tau$ evaluators yet raises winner agreement for four
(Table~\ref{tab:meanscore}), and the expected-value readout has the same
split effect, nearly all of it from breaking ties
(Table~\ref{tab:ev}). Every interval for these changes contains zero, so
neither rule is established as better.

\subsection{The reference winner depends on whose preferences count}
\label{sec:population}

Under the three resampling units, the reference
winner remains $\pi_0$-FAST. When each lab or each rater counts once,
or when the dominant contributor is removed, the winner becomes
PG-FAST-DROID or PG-FSQ (Figure~\ref{fig:selection}b and Table~\ref{tab:headlinefull}, first
rows). None of these alternative winners holds in more than 0.54 of draws.
Which evaluator agrees best with humans depends on the target
(Figure~\ref{fig:selection}b). Under session resampling, LLM-as-a-Verifier
has the highest winner agreement among the open-weight configurations
(0.795). Under each reweighted target, its
winner agreement falls to 0.25--0.38, and a different evaluator leads.
RoboReward-8B leads when each site counts equally (0.477). Qwen2.5-VL-72B
leads when each rater counts equally (0.303). InternVL3-8B, one of the lowest
under session resampling, leads when the dominant contributor is removed
(0.413). Reweighting only the
reference, with each selection rule fixed, lowers the human progress score's
winner agreement as far as that of the evaluators that pick
$\pi_0$-FAST. This drop therefore measures how far the reference itself moves
(Appendix~\ref{app:full}). The reference carries a clear signal,
because the human progress score keeps its
winner agreement between 0.633 and 0.967 under all six resampling units and targets.

\subsection{More policies}
\label{sec:thresholds}

The seven-policy reference follows a registered inclusion rule of at least
600 episodes per policy. Lowering the threshold to 300 episodes adds
$\pi_{0.5}$ and 534 sessions, scored with all eight
evaluators (Table~\ref{tab:thresh}). The new policy becomes the reference
winner and holds that place in 0.838 of draws. The main findings still hold.
The $\tau$ intervals of the positive evaluators overlap, and their winner
agreement varies widely (Table~\ref{tab:thresh}). Three evaluators pick the
new winner, but Qwen2.5-VL-72B and LLM-as-a-Verifier,
which picked the winner among seven policies, stay with $\pi_0$-FAST,
now the runner-up. On its own sessions, LLM-as-a-Verifier's winner agreement
falls from 0.827 to 0.197, although its $\tau$ remains high ($+0.786$) and its
regret small (0.13). Winner agreement in one candidate set therefore says
little about the next set, and the audit has to be rerun whenever the set
changes. SigLIP2-B/16 again picks the last policy
(regret 3.3), even though its $\tau$ interval now contains zero.

\begin{table}[t]
\caption{Three inclusion rules (minimum episodes per policy),
own sessions. $\tau$, winner agreement, and mean regret (reference log-strength): ranges over the seven
positive-$\tau$ evaluators, with SigLIP2-B/16 shown separately. The
15-policy winner is an added policy with only 58 episodes
(\texttt{dreaming\_zebra} in RoboArena).}
\label{tab:thresh}
\begin{center}
\footnotesize
\setlength{\tabcolsep}{3.5pt}
\begin{tabular}{lrrlcccrr}
\toprule
rule & policies & sessions & \stk{reference winner}{(holds)} & $\tau$ range & \stk{winner}{agreement} & regret & \stk{SigLIP2-B/16}{$\tau$} & \stk{SigLIP2-B/16}{regret} \\
\midrule
$\geq600$ & 7 & 2{,}553 & $\pi_0$-FAST (0.940) & $+0.62$--$+0.81$ & 0.21--0.83 & 0.02--0.15 & $-0.714$ & 3.13 \\
$\geq300$ & 8 & 3{,}087 & $\pi_{0.5}$ (0.838) & $+0.50$--$+0.86$ & 0.10--0.58 & 0.08--0.22 & $-0.357$ & 3.31 \\
all & 15 & 3{,}284 & 58-episode policy (0.667) & $+0.26$--$+0.71$ & 0.38--0.69 & 0.25--0.81 & $-0.219$ & 2.01 \\
\bottomrule
\end{tabular}
\end{center}
\end{table}

\subsection{Training labels and implementation changes}
\label{sec:overconfidence}

\textbf{Training on the reference's labels.} RoboReward is trained on RoboArena episodes with their human progress scores
\citep{roboreward}, including 1{,}322 of our 5{,}106 audit episodes. These
scores come from the same raters, in the same sitting, as the reference
preferences and agree with them in 94.1\% of sessions. The overlap thus leaks the
reference's labels as well as its episodes. On the \emph{clean cohort}, the
1{,}839 sessions with both episodes outside RoboReward's training data and a
refit reference, Qwen2.5-VL-7B's pick moves to the reference winner.
RoboReward also overtakes LLM-as-a-Verifier under all three resampling units
(Appendix~\ref{app:blind}). The clean reference is more concentrated on one
rater (73.8\% against 53.7\%), so this difference is not the effect of
removing contamination.

\textbf{Implementation changes.}\label{sec:fragility} Changing one equally valid implementation detail changes up to a quarter of
an evaluator's verdicts (Appendix~\ref{app:env}). Under a torch-version
change, Cosmos-Reason2-8B, which uses chain-of-thought, changes its verdict on
23.1\% of a 1{,}024-episode sample. InternVL3-8B changes 1.6\% under the same change and 17.2\% under an
attention-kernel change, while the RoboReward models and SigLIP2-B/16 flip no
preference. On the full audit set, InternVL3-8B's
kernel change alters many scores and session outcomes, but nearly all are ties
forming or breaking, and the pick does not change (Table~\ref{tab:rerun}). A noise floor should therefore name the
changed setting and be followed through to the selection, because changed
scores overstate changed selections. Resending identical requests to
Claude Opus 5.5 changes 6 of 64 scores, on an axis the client cannot control
(Appendix~\ref{app:apijudge}).

\section{Discussion}
\label{sec:discussion}

\subsection{A report card for policy evaluators}

\looseness=1
We recommend that every automatic evaluator paper
report five things. Our script computes each of them from per-episode
scores. \emph{(1) Selection beside correlation.} Report the frozen pick and
its regret with its interval, the held-out regret compared with a random pick among the
competitive policies, and the winner agreement, which shows how stable the
pick is. \emph{(2) The reference population.} Report who produced the labels,
how concentrated the labels are, and the result of at least one reweighting
of raters or sites. \emph{(3) The decision rule.} Report the readout and the
aggregation. In our study, each of them raised winner agreement in some cases
and lowered it in others. \emph{(4) The noise floor at the decision level.}
Report how many scores, session outcomes, and selections change under an
equally valid configuration. \emph{(5) Label-level contamination.} Report
whether the evaluator was trained on the human reference's own labels. The
repository holds a card for each evaluator in~this~\mbox{paper}~\mbox{(Appendix~\ref{app:artifacts}).}

\subsection{Limitations}
\label{sec:limits}
\label{sec:blind}
The study covers two benchmarks, one near-tied and one with a clear
winner. On RoboArena it covers seven related policies on one embodiment
(one type of robot) and one pool of human raters. Five of the seven
share a PaliGemma backbone, making near-ties at the top likely.
The decision-level analyses on RoboArena are exploratory. On
ArmnetBench the labels come from the on-site operator
(Appendix~\ref{app:armnet}).
Rater, site, and task mix cannot be separated on RoboArena, so the rater and site columns are sensitivity analyses,
and population results describe the RoboArena pool as a whole.

We did not evaluate world models, and ran no simulator on our seven
policies. We audited one API judge, whose version and sampling
the client cannot control. Our results describe
the configurations we ran and do not extend to whole model families. Each evaluator sees one exterior camera,
while the raters watch the robot. The human progress score is thus a
control aligned with the human reference and has information the evaluators
lack. Section~\ref{sec:siglip} reports the effect of other cameras.

\section{Conclusion}
\label{sec:conc}

We introduced a decision-level audit that reports the policy an automatic
evaluator would deploy, what that pick costs, and the uncertainty of both the
cost and the human reference. The value of rank correlation did not show
which picks were safe or what a miss cost. On ArmnetBench, where the winner
is clear, five of the eight open-weight evaluators picked it, and the other
three picked policies 12.5 to 32.6 success points worse. Qwen2.5-VL-72B and
RoboReward-4B had overlapping rank-correlation intervals,
neither significant under an exact permutation test, yet only RoboReward-4B's
pick cost 12.5 points. A scorer that detected success better than
every evaluator picked a policy 18.2 points worse. On RoboArena, with the exterior camera, every evaluator with a
positive rank correlation picked the reference winner or the runner-up. The
runner-up costs 0.18 $[0.00, 0.38]$ of reference log-strength, because the reference's
own top two policies are nearly tied. SigLIP2-B/16 ranked the
RoboArena policies almost in reverse and picked the worst one. Its regret
stayed large even where its rank-correlation interval contained zero.

Counting raters or sites equally changed the reference winner. Adding one
stronger policy made two evaluators that had picked the winner miss the new one,
so the audit has to be rerun whenever the candidate set changes. Evaluators should therefore be validated by the cost of their pick, with its
uncertainty, against a named population and candidate set. Our report
card computes this audit for any new evaluator from its per-episode scores
with one command on a CPU.
\label{sec:endmain}

\clearpage
\section*{Statement on the use of large language models}

We used large language models for two purposes: to polish the writing of this
manuscript, and to write part of the analysis and evaluation code. All
research ideas, the experimental design, the registration, and the
interpretation of results are the authors' own. The authors reviewed the
generated code, verified every number, table and figure against the
archived run outputs, and checked every citation against its source. The
authors take full responsibility for the content of this paper.

\section*{Reproducibility statement}

The registered protocol fixes the policy set, the aggregation rule, the
hypotheses, the decision rules, the compliance threshold (the largest share of unparsed replies an
evaluator may have), and the software
environment. Appendix~\ref{app:prereg} presents the hypotheses, their outcomes,
and what changed after registration, and Table~\ref{tab:claimstatus} separates
registered from exploratory results. Every checkpoint is pinned to an exact
revision and the software environment is pinned (Appendix~\ref{app:setup}),
and Appendix~\ref{app:env} reports what changes when a pin is varied. Raw model
output is stored for every episode, so every score can be re-derived without a
GPU. Every interval uses a fixed bootstrap seed. The frozen reference ranking with its bootstrap draws, the audit suite, the
per-run aggregation outputs, and the coefficient-level literature table are
released at \url{https://github.com/dongdongbh/selection-regret}.

\section*{Ethics statement}

This study uses the publicly released RoboArena data dump \citep{roboarena},
distributed under a permissive license, which contains robot episode video and
human preference labels tagged with each rater's name and site. We use these
fields only to group sessions. We collected no new human-subject data. We
report agreement between automatic evaluators and existing human labels, and we
make no claim about the quality of any individual human annotator. One rater
at one site supplies 53.7\% of the sessions. Because that rater and that site
coincide, naming the site would identify a person, so the paper and the
released bundle refer to sites and raters only by pseudonyms.

The paper is critical of published evaluation practice, so we state our standard
for that criticism. We re-derive intervals from numbers those papers report
themselves, we apply the same statistical treatment to our own results, and we
report our own failed control and our own changes to the registered plan with the same
prominence as our positive findings. We name evaluator systems because the
claims we examine are public and attributable. We do not attribute error to
individuals.

Automatic evaluators are attractive because real-robot evaluation is expensive,
and that cost falls hardest on labs without hardware. An evaluator that is
confidently wrong is worse for those labs than an honest interval, which is the
practical reason for this audit.

\setlength{\bibsep}{6pt plus 2pt}
\bibliographystyle{plainnat}
\bibliography{ref/robojudge}

\appendix
\clearpage
\begin{center}
{\Large\bfseries Appendix}
\end{center}

The appendix gives the evidence behind each claim in the main text.
Appendix~\ref{app:setup} describes the audit setup and
Appendix~\ref{app:human} the reference ranking and its population targets.
Appendices~\ref{app:full}--\ref{app:decisive} report selection and
decisiveness (how often an evaluator avoids ties) for every evaluator and target (Section~\ref{sec:h1} and
Section~\ref{sec:population}). Appendix~\ref{app:ev} varies the readout and
the aggregation, Appendix~\ref{app:env} the implementation, and
Appendix~\ref{app:thresholds} the set of policies. Appendix~\ref{app:blind}
covers the controls, Appendix~\ref{app:b1} the published correlations, and
Appendix~\ref{app:prereg} the registered hypotheses and their outcomes.
Appendix~\ref{app:simpler} applies the audit to SIMPLER's published
success rates, Appendix~\ref{app:apijudge} audits a proprietary API judge,
Appendix~\ref{app:armnet} audits ArmnetBench, and Appendix~\ref{app:camera2}
tests the other camera views.
Appendices~\ref{app:related_ext} and~\ref{app:artifacts} give extended
related work and the released code and data.

\section{Audit setup}
\label{app:setup}

\begin{figure}[htbp]
\centering
\includegraphics[width=\linewidth]{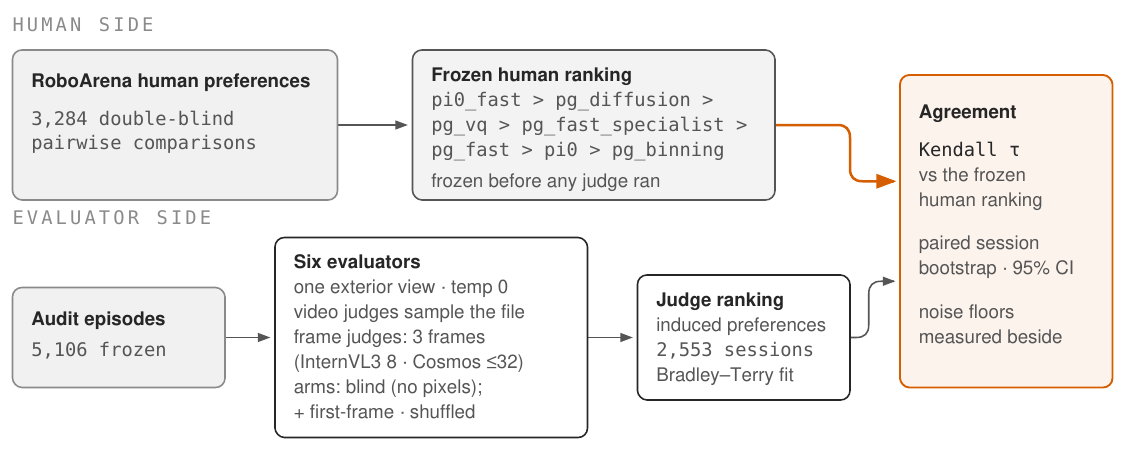}
\caption{The registered campaign pipeline. RoboArena's double-blind comparisons fix a
Bradley--Terry reference ranking over the seven policies with at least 600
episodes, frozen before any evaluator ran. Each evaluator scores the 5{,}106
audit episodes. Within each of the 2{,}553 sessions, its higher-scored episode is
its preference (equal scores tie), and the same Bradley--Terry code yields its
ranking. Reference and evaluator are refit on the same resampled sessions in
every bootstrap draw. The decision-level measures (winner agreement, regret,
frozen choice, held-out selection, reweighted targets) and the two added
configurations are computed from the same scores.}
\label{fig:pipeline}
\end{figure}

Figure~\ref{fig:pipeline} shows how the reference and each evaluator's ranking
are built from the same sessions.

\paragraph{Evaluator configurations.} The evaluator's ranking uses the same
Bradley--Terry code as the reference, and the two pipelines agree to
$5\times10^{-7}$. Every evaluator sees one exterior camera,
chosen in the fixed priority right, then left, then wrist. RoboReward-4B and
-8B, Qwen2.5-VL-7B and -72B, and Cosmos-Reason2-8B read the video through
their own processors. Cosmos-Reason2-8B is capped at 32 frames to fit in memory. This departs from its model
card (5{,}043 of 5{,}106 episodes decode exactly 32 frames, and
every exception is a clip too short to reach the cap). InternVL3-8B receives 8
frames and SigLIP2-B/16 receives 3 frames sampled by our code. The VLM judges
and the reward models answer on the 1--5 progress scale of RoboReward's prompt.
SigLIP2-B/16 scores the mean instruction--frame cosine similarity. All
registered evaluators decode greedily (always taking the most likely token). Prompts, frame plans, and checkpoint
revisions are in the released repository.

\paragraph{Parsing.} A reply is scored if it contains an in-range answer.
Cosmos-Reason2-8B declares an answer tag (a marked field that holds its answer) and
sometimes writes the number without the registered prefix (``ANSWER:''). Accepting a bare in-range number inside its declared tag
recovers 635 rows and lowers its parse failure from 12.6\% to 0.16\%. No other
evaluator declares a tag, so the rule changes no other row. Under the stricter
rule Cosmos-Reason2-8B exceeds the 5\% compliance threshold and would be excluded. Its
pick is unchanged (PG-diffusion, the runner-up), its $\tau$ becomes
$+0.714$, and its winner agreement becomes 0.181, 0.044, and 0.051 under
session, rater, and site resampling (0.233, 0.110, 0.112 under the widened
rule). No conclusion depends on the rule (Table~\ref{tab:a6}).

\begin{table}[htbp]
\caption{Cosmos-Reason2-8B under the strict and the widened parse rule.}
\label{tab:a6}
\begin{center}
\small
\begin{tabular}{lrrlr}
\toprule
parse rule & sessions & $\tau$ & 95\% CI & parse failure \\
\midrule
strict (prefix required) & 1{,}964 & $+0.714$ & $[+0.238, +0.905]$ & 12.59\% \\
widened (tag content)    & 2{,}545 & $+0.619$ & $[+0.238, +0.905]$ & 0.16\% \\
\bottomrule
\end{tabular}
\end{center}
\end{table}

\paragraph{The two added configurations.} Qwen2.5-VL-72B runs the registered
Qwen protocol unchanged at 72B scale. LLM-as-a-Verifier \citep{llmv2026}
reads a continuous progress score as the expectation over the answer tokens'
probabilities. We run it on Qwen3.5-9B with temperature 1.0, granularity 20 (the number of answer letters),
and four repeats, as in the library's example. The original paper's robotics
result uses Qwen3.6-35B with eight repeats. The vLLM inference server cannot run on our hardware, so
we serve the model through the \texttt{transformers} library. The verifier library's prompt, sampling
request, and readout are unchanged. Because it samples at temperature 1.0, an
independent full rerun reverses 9--10\% of its induced preferences. The main
tables report the original run, and Appendix~\ref{app:llmvnoise} reports two
further complete runs.

\begin{table}[htbp]
\caption{GPU time of the scoring runs. The 72B model needs two 80 GB or larger
cards. Everything else ran on one 48 GB L40S per process.}
\label{tab:compute}
\begin{center}
\footnotesize
\begin{tabular}{lrl}
\toprule
run & episodes & GPU time \\
\midrule
six registered evaluators, audit set & 5{,}106 each & 23.7 L40S-hours (Cosmos-Reason2-8B 8.8) \\
Qwen2.5-VL-72B, audit set & 5{,}106 & 2.4 hours on 2 H100 \\
LLM-as-a-Verifier, audit set & 5{,}106 & 8.3 L40S-hours \\
LLM-as-a-Verifier, two further runs & 5{,}106 each & about 9 L40S-hours each \\
expected-value readouts, five judges & 5{,}106 each & 13.0 L40S-hours (Cosmos-Reason2-8B 9.6) \\
six registered evaluators, extension & 1{,}462 each & 3.6 L40S-hours \\
LLM-as-a-Verifier, extension & 1{,}462 & 2.5 L40S-hours \\
Qwen2.5-VL-72B, extension & 1{,}462 & 0.9 hours on 2 H200 \\
\bottomrule
\end{tabular}
\end{center}
\end{table}

\paragraph{Pinned environment.} All runs use torch 2.11.0, torchvision 0.26.0,
and transformers 4.57.1 with the PyAV and decord video decoders. Decoder pairs agree to a
maximum absolute pixel difference of 0. The pin affects cost as well as
numerics. Under the older torch, a slow 3-D convolution kernel raises the campaign cost to 112 L40S-hours (NVIDIA GPU-hours) instead of
23.7.

\paragraph{Compute.} Table~\ref{tab:compute} lists the GPU time of each scoring
run. Analyses of stored scores run on CPU. The noise-floor shards and the
implementation reruns of Appendix~\ref{app:env} are not itemized.

\section{The reference ranking and its population}
\label{app:human}
\label{app:a3new}

\paragraph{The seven policies.} All seven reference policies are
vision-language-action models fine-tuned on DROID. Two start from the robot
model $\pi_0$ \citep{pizero}. Of these, $\pi_0$ decodes actions by flow
matching (a continuous generative method) and $\pi_0$-FAST by FAST
tokens (compressed discrete action codes) \citep{fast}. The other five start
from the VLM PaliGemma \citep{paligemma}, and they differ only in how they
represent actions. PG-diffusion uses flow matching, like
$\pi_0$. Both PG-FAST-DROID and PG-FAST+ use FAST
tokens, the first from a tokenizer trained on DROID and the second from the
universal FAST+ tokenizer. PG-FSQ uses finite scalar quantization,
which maps each action dimension to a fixed set of discrete levels
\citep{fsq}. PG-binning splits each dimension into bins, as in RT-2
and OpenVLA \citep{rt2,openvla}. Table~\ref{tab:human} and Figure~\ref{fig:pipeline}
keep RoboArena's identifiers. In these, PG is \texttt{paligemma} or \texttt{pg},
PG-FSQ is \texttt{vq}, PG-FAST-DROID is \texttt{fast\_specialist}, and
PG-FAST+ is \texttt{fast}.

Table~\ref{tab:human} gives the reference ranking with its intervals and the
episodes behind each policy.

\begin{table}[htbp]
\caption{The reference ranking, fit on the 2{,}553 sessions that compare two of
the seven policies. Bradley--Terry log-strength $\theta$ with a 95\% percentile
interval over 10{,}000 session bootstrap draws. Ties count as half a win to
each side, and mean log-strength is fixed at zero. \emph{Episodes in dump}: the
policy's episodes in all 3{,}284 sessions, which set eligibility. A group of 599 sessions
records up to seven policies but compares only two, so 3{,}021 of these 8{,}815
episodes are never compared. These 599 sessions come from one early two-week
phase of RoboArena. The preference always compares slots A and B (the two policy positions of a
session). The policy in
slot A is spread nearly evenly over the seven (66 to 99 sessions each), and all
21 pairs occur 20 to 40 times. This pattern fits slots assigned before the rollouts.
\emph{Audit comparisons}: its appearances in the 2{,}553 reference sessions
($2\times 2{,}553 = 5{,}106$ in total).}
\label{tab:human}
\begin{center}
\footnotesize
\setlength{\tabcolsep}{3.5pt}
\begin{tabular}{rlrrrl}
\toprule
rank & policy & \stk{episodes}{in dump} & \stk{audit}{comparisons} & $\theta$ & 95\% CI \\
\midrule
1 & \texttt{pi0\_fast\_droid}                & 1{,}168 & 642 & $+0.648$ & $[+0.514,+0.790]$ \\
2 & \texttt{paligemma\_diffusion\_droid}     & 1{,}171 & 654 & $+0.472$ & $[+0.345,+0.606]$ \\
3 & \texttt{paligemma\_vq\_droid}            & 1{,}198 & 660 & $+0.443$ & $[+0.309,+0.581]$ \\
4 & \texttt{paligemma\_fast\_specialist\_droid} & 1{,}392 & 847 & $+0.427$ & $[+0.312,+0.546]$ \\
5 & \texttt{paligemma\_fast\_droid}          & 1{,}387 & 851 & $+0.365$ & $[+0.252,+0.486]$ \\
6 & \texttt{pi0\_droid}                      & 1{,}431 & 898 & $+0.113$ & $[-0.005,+0.231]$ \\
7 & \texttt{paligemma\_binning\_droid}       & 1{,}068 & 554 & $-2.469$ & $[-2.785,-2.216]$ \\
\bottomrule
\end{tabular}
\end{center}
\end{table}

Across session draws, rank 1 is displaced in 6.0\% of draws, ranks 2 and 3
exchange with probability 0.376, ranks 3 and 4 with 0.436, and ranks 4 and 5
with 0.224. Rank 7 is never displaced. Five of the 21 pairs have a bootstrap
ordering probability (the share of draws that rank one above the other)
between 0.2 and 0.8, so the reference cannot order them.

\paragraph{Fit of the reference model.} The Bradley--Terry model fits the 21
pairwise win shares well. The sum of squared Pearson residuals is 12.7, and a
parametric bootstrap from the fitted model exceeds it in 40\% of 2{,}000
simulated datasets. The largest residual ($|1.73|$, $\pi_0$-FAST over
PG-FAST-DROID) is exceeded in 35\%. Each pair has 68 to 228
sessions from 7 to 11 sites. Dropping ties instead of counting them as half
wins leaves the reference winner and its stability (0.935) unchanged, and
changes no evaluator's pick.

\paragraph{Population targets.} The dump records who rated each session and
where. Table~\ref{tab:a4clusters} lists the candidate clustering units (groupings of
sessions whose outcomes may be correlated).
Resampling sessions, tasks, rater-days, or days leaves interval widths
unchanged. Dependence appears only at the rater and site level, where one
cluster holds 53.7\% of sessions. That cluster is one rater at one site, so
``remove the dominant rater'' and ``remove the dominant site'' are the same
analysis. Table~\ref{tab:inftarget} states the question each target answers,
and Table~\ref{tab:a3human} shows the reference under each.

\begin{table}[htbp]
\caption{Candidate clustering units in the RoboArena dump.}
\label{tab:a4clusters}
\begin{center}
\small
\begin{tabular}{lrrrrr}
\toprule
unit & clusters & largest & share in largest & median size & singletons \\
\midrule
session                     & 2{,}553 & 1       & 0.0\%  & 1  & 2{,}553 \\
task instruction            & 1{,}927 & 28      & 1.1\%  & 1  & 1{,}649 \\
rater $\times$ calendar day & 323     & 50      & 2.0\%  & 6  & 57 \\
calendar day                & 153     & 139     & 5.4\%  & 13 & 4 \\
rater                       & 44      & 1{,}370 & 53.7\% & 9  & 12 \\
site                        & 12      & 1{,}370 & 53.7\% & 95 & 1 \\
\bottomrule
\end{tabular}
\end{center}
\end{table}

\begin{table}[htbp]
\caption{The question each target answers.}
\label{tab:inftarget}
\begin{center}
\small
\begin{tabular}{l>{\raggedright\arraybackslash}p{0.62\textwidth}}
\toprule
target & question \\
\midrule
session resampling & would a fresh sample of sessions from this pool, with these raters, sites, and tasks, select the same policy? \\
rater resampling & would a fresh set of raters from the same pool, each bringing all their sessions, select it? \\
site resampling & would a fresh set of evaluation sites select it? With 12 sites, one holding over half the data, this is the coarsest unit the data support. \\
equal weight per site / rater & what would the pool select if every site (rater) counted equally, however many sessions it contributed? \\
dominant contributor removed & does the selection survive without the one rater and site that supply 53.7\% of sessions? This removes that site's tasks too. \\
\bottomrule
\end{tabular}
\end{center}
\end{table}

\begin{table}[!htb]
\caption{The reference under each target. P(\#1 preferred to \#2) is the fitted
probability that $\pi_0$-FAST is preferred to PG-diffusion, the
full-data first and second, under that target.}
\label{tab:a3human}
\begin{center}
\footnotesize
\begin{tabular}{lrlrl}
\toprule
target & sessions & winner & \stk{P(winner}{holds)} & \stk{P(\#1 preferred to \#2)}{\relax[95\% CI]} \\
\midrule
session & 2{,}553 & $\pi_0$-FAST & 0.940 & 0.544 $[0.495, 0.591]$ \\
rater & 2{,}553 & $\pi_0$-FAST & 0.686 & 0.544 $[0.457, 0.590]$ \\
site & 2{,}553 & $\pi_0$-FAST & 0.682 & 0.544 $[0.465, 0.589]$ \\
equal weight per site & 2{,}553 & PG-FAST-DROID & 0.453 & 0.516 $[0.446, 0.593]$ \\
equal weight per rater & 2{,}553 & PG-FSQ & 0.523 & 0.606 $[0.472, 0.729]$ \\
without site B & 2{,}159 & $\pi_0$-FAST & 0.977 & 0.560 $[0.507, 0.612]$ \\
without site C & 2{,}235 & $\pi_0$-FAST & 0.889 & 0.534 $[0.483, 0.585]$ \\
\textbf{w/o dominant contributor} & \textbf{1{,}183} & \textbf{PG-FSQ} & \textbf{0.512} & 0.521 $[0.455, 0.587]$ \\
\bottomrule
\end{tabular}
\end{center}
\end{table}

On the matched cohort, even under session resampling, the first two policies
are separated by a fitted win probability of only 0.545 $[0.497, 0.594]$.

Leaving out any one of the other eleven sites changes no evaluator's
conclusion. Only leaving out the dominant contributor does (Table~\ref{tab:a3loso}).

\begin{table}[!htb]
\caption{Leave-one-site-out: range of each evaluator's $\tau$ over the 12 fits,
and how many of the 12 intervals contain zero.}
\label{tab:a3loso}
\begin{center}
\small
\begin{tabular}{llrl}
\toprule
evaluator & $\tau$ range, 12 fits & fits incl.\ zero & which site \\
\midrule
RoboReward-4B       & $+0.429$ to $+0.905$ & 0 & --- \\
RoboReward-4B clean & $+0.333$ to $+0.905$ & 1 & dominant \\
RoboReward-8B       & $+0.429$ to $+0.810$ & 0 & --- \\
RoboReward-8B clean & $+0.143$ to $+0.810$ & 1 & dominant \\
Cosmos-Reason2-8B   & $+0.429$ to $+0.714$ & 1 & dominant \\
Qwen2.5-VL-7B      & $+0.429$ to $+0.905$ & 0 & --- \\
InternVL3-8B        & $+0.619$ to $+0.810$ & 0 & --- \\
SigLIP2-B/16        & $-0.810$ to $-0.333$ & 1 & dominant \\
\bottomrule
\end{tabular}
\end{center}
\end{table}

\section{Selection under every target}
\label{app:full}
\label{app:a1}

\paragraph{Weighted targets.} For ``sites equal'' each session is weighted by
$1/n_s$, where $n_s$ is the number of sessions from its site, rescaled so the
weights sum to the number of sessions. The weights enter the win counts of both
the reference and the evaluator fit, and sites are resampled as clusters.
``Raters equal'' does the same with raters. With all weights equal to one the
weighted fit reproduces the unweighted one exactly.

\paragraph{Regret distribution.} Table~\ref{tab:regretcurve}
presents the full regret distribution under the session unit. Its last column is the probability,
under the reference's own Bradley--Terry model, that the reference winner
is preferred to the evaluator's pick. For every evaluator with positive $\tau$ it
averages between 0.506 and 0.540, close to a coin flip.

\begin{table}[htbp]
\caption{Share of draws with regret at most $\delta$ (reference log-strength),
session unit, matched cohort, and the mean probability that the
winner is preferred to the pick. Claude Opus 5.5: 2{,}496 sessions.}
\label{tab:regretcurve}
\begin{center}
\small
\setlength{\tabcolsep}{4pt}
\begin{tabular}{lrrrrrr}
\toprule
evaluator & $\delta=0.05$ & 0.10 & 0.20 & 0.30 & 0.50 & P(winner preferred) \\
\midrule
RoboReward-4B & 0.372 & 0.448 & 0.685 & 0.899 & 0.999 & 0.533 \\
RoboReward-8B & 0.474 & 0.563 & 0.801 & 0.957 & 1.000 & 0.524 \\
Cosmos-Reason2-8B & 0.214 & 0.309 & 0.615 & 0.885 & 0.999 & 0.540 \\
Qwen2.5-VL-7B & 0.359 & 0.456 & 0.739 & 0.937 & 1.000 & 0.530 \\
InternVL3-8B & 0.224 & 0.323 & 0.630 & 0.892 & 1.000 & 0.539 \\
SigLIP2-B/16 & 0.000 & 0.000 & 0.000 & 0.000 & 0.000 & 0.957 \\
Qwen2.5-VL-72B & 0.627 & 0.702 & 0.872 & 0.975 & 1.000 & 0.516 \\
LLM-as-a-Verifier & 0.840 & 0.884 & 0.960 & 0.994 & 1.000 & 0.506 \\
Claude Opus 5.5 & 0.977 & 0.991 & 0.999 & 1.000 & 1.000 & 0.501 \\
human progress score & 0.996 & 1.000 & 1.000 & 1.000 & 1.000 & 0.500 \\
\bottomrule
\end{tabular}
\end{center}
\end{table}

\paragraph{SigLIP2-B/16 under every target.} SigLIP2-B/16's $\tau$ interval contains
zero when sites are resampled ($[-0.810,\allowbreak +0.048]$). Its regret, however, stays
between 1.7 and 3.1 under five of the six resampling units and targets, and it
is 1.1 when raters count equally.

\paragraph{Held-out selection.} Table~\ref{tab:heldout} separates the data a
selector sees from the data that scores it. The matched cohort is split at random 2{,}000 times,
stratified by policy pair. In each split the reference is fit on one
half (1{,}249 sessions), and each selector picks a policy from $m$ sessions of
the other half. Held-out regret is the reference log-strength the pick gives
up. The held-out reference winner is $\pi_0$-FAST in 0.950 of splits.
Two baselines anchor the scale: a uniformly random policy, and a fixed choice of
$\pi_0$, the first released generalist policy in the set (RoboArena has
no predeclared incumbent). Even the raters' own preferences on all 1{,}249 selection sessions
find the held-out winner in only 0.887 of splits, so part of the remaining
regret is disagreement between the two halves of the reference.

Because the splits overlap, intervals come from an outer bootstrap. It draws 1{,}000 resamples of the sessions,
stratified by policy pair, runs 100 fresh splits on each, and takes the 95\% percentile
interval of the mean held-out regret over the resamples. Differences are paired
within each resample. Over all seven policies every evaluator except SigLIP2-B/16
outperforms a random pick by 0.47 to 0.61, with every interval excluding zero, but a
random pick sometimes lands on PG-binning. Table~\ref{tab:heldout6}
repeats the analysis on the 1{,}954 sessions that compare two of the six
competitive policies. Among these, the random pick gives up 0.252 $[0.168, 0.385]$.
We use its exact expectation, the reference winner's log-strength minus the
mean log-strength, so the baseline adds no sampling noise.
There the gain over a random pick is 0.06 to 0.11 with 200 selection sessions, and every
interval excludes zero. With
the full half (977 sessions), the gain interval excludes zero only for
LLM-as-a-Verifier and Qwen2.5-VL-72B. No evaluator's gap to
the raters' own preferences, and no gap between LLM-as-a-Verifier and another
evaluator except SigLIP2-B/16, is established.
Over all seven policies at the full budget of 1{,}249 selection sessions,
the six paired gaps in held-out regret between LLM-as-a-Verifier and the other
positive-$\tau$ evaluators lie between $-0.135$ $[-0.276,+0.045]$
(RoboReward-4B) and $-0.053$ $[-0.194,+0.102]$ (Qwen2.5-VL-72B), and every
interval contains zero.

\begin{table}[!htb]
\caption{Held-out selection on the matched cohort: mean regret of the pick
against a reference fit on disjoint sessions, by the number $m$ of selection
sessions, and how often the pick is the held-out winner at the full budget.
2{,}000 splits.}
\label{tab:heldout}
\begin{center}
\footnotesize
\begin{tabular}{lccccc}
\toprule
& \multicolumn{4}{c}{mean held-out regret} & \\
\cmidrule(lr){2-5}
selector & $m=50$ & $m=200$ & $m=800$ & $m=1{,}249$ & \stk{picks held-out}{winner, $m=1{,}249$} \\
\midrule
RoboReward-4B & 0.200 & 0.187 & 0.182 & 0.185 & 0.296 \\
RoboReward-8B & 0.194 & 0.174 & 0.159 & 0.155 & 0.361 \\
Cosmos-Reason2-8B & 0.210 & 0.193 & 0.180 & 0.182 & 0.148 \\
Qwen2.5-VL-7B & 0.203 & 0.170 & 0.140 & 0.144 & 0.279 \\
InternVL3-8B & 0.210 & 0.190 & 0.179 & 0.179 & 0.162 \\
SigLIP2-B/16 & 1.629 & 2.651 & 3.123 & 3.123 & 0.000 \\
Qwen2.5-VL-72B & 0.186 & 0.155 & 0.117 & 0.103 & 0.527 \\
LLM-as-a-Verifier & 0.184 & 0.138 & 0.077 & 0.050 & 0.757 \\
\midrule
human progress score & 0.169 & 0.124 & 0.045 & 0.014 & 0.923 \\
human preferences & 0.167 & 0.131 & 0.063 & 0.029 & 0.887 \\
random pick (expectation) & 0.658 & 0.658 & 0.658 & 0.658 & 0.143 \\
fixed choice of $\pi_0$ & 0.557 & 0.557 & 0.557 & 0.557 & 0.000 \\
\bottomrule
\end{tabular}
\end{center}
\end{table}

\begin{table}[!htb]
\caption{Held-out selection among the six competitive policies: mean held-out
regret and gain over a random pick (random minus selector), with 95\%
outer-bootstrap intervals (1{,}000 resamples), at 200 and at all 977 selection
sessions. The random pick's regret is its exact expectation, 0.252
$[0.168, 0.385]$.}
\label{tab:heldout6}
\begin{center}
\footnotesize
\setlength{\tabcolsep}{1.5pt}
\begin{tabular}{lcccc}
\toprule
& \multicolumn{2}{c}{held-out regret} & \multicolumn{2}{c}{gain over random} \\
\cmidrule(lr){2-3}\cmidrule(lr){4-5}
selector & $m=200$ & $m=977$ & $m=200$ & $m=977$ \\
\midrule
RoboReward-4B & \stk{0.185}{$[0.104,0.289]$} & \stk{0.172}{$[0.028,0.325]$} & \stk{0.067}{$[0.009,0.169]$} & \stk{0.080}{$[-0.032,0.305]$} \\
RoboReward-8B & \stk{0.176}{$[0.103,0.284]$} & \stk{0.136}{$[0.016,0.291]$} & \stk{0.076}{$[0.012,0.189]$} & \stk{0.116}{$[-0.003,0.324]$} \\
Cosmos-Reason2-8B & \stk{0.197}{$[0.102,0.328]$} & \stk{0.184}{$[0.055,0.345]$} & \stk{0.055}{$[0.001,0.141]$} & \stk{0.068}{$[-0.023,0.212]$} \\
Qwen2.5-VL-7B & \stk{0.172}{$[0.097,0.297]$} & \stk{0.144}{$[0.032,0.297]$} & \stk{0.080}{$[0.014,0.165]$} & \stk{0.108}{$[-0.003,0.276]$} \\
InternVL3-8B & \stk{0.185}{$[0.103,0.316]$} & \stk{0.173}{$[0.052,0.338]$} & \stk{0.067}{$[0.010,0.152]$} & \stk{0.079}{$[-0.018,0.241]$} \\
SigLIP2-B/16 & \stk{0.322}{$[0.195,0.495]$} & \stk{0.444}{$[0.185,0.652]$} & \stk{$-$0.070}{$[-0.172,0.026]$} & \stk{$-$0.192}{$[-0.338,0.042]$} \\
Qwen2.5-VL-72B & \stk{0.146}{$[0.087,0.254]$} & \stk{0.092}{$[0.009,0.261]$} & \stk{0.106}{$[0.037,0.205]$} & \stk{0.160}{$[0.012,0.336]$} \\
LLM-as-a-Verifier & \stk{0.138}{$[0.075,0.250]$} & \stk{0.073}{$[0.004,0.235]$} & \stk{0.114}{$[0.041,0.222]$} & \stk{0.179}{$[0.040,0.340]$} \\
\midrule
human progress score & \stk{0.112}{$[0.073,0.145]$} & \stk{0.012}{$[0.000,0.116]$} & \stk{0.140}{$[0.056,0.292]$} & \stk{0.240}{$[0.061,0.385]$} \\
human preferences & \stk{0.124}{$[0.085,0.151]$} & \stk{0.026}{$[0.000,0.123]$} & \stk{0.128}{$[0.053,0.284]$} & \stk{0.226}{$[0.051,0.385]$} \\
\bottomrule
\end{tabular}
\end{center}
\end{table}

\paragraph{The decision versus the procedure.} Winner agreement refits the
evaluator in every draw, so it measures the stability of the selection
procedure. Table~\ref{tab:frozen} instead freezes the one pick each evaluator
makes from the full data and measures its reference regret under resampling.
It also reports \emph{fixed-selector} targets, in which only the reference is
reweighted (sites or raters counted equally, or the dominant contributor
removed) while the evaluator keeps its unweighted selection rule. Under these,
winner agreement falls below its session-unit value for every evaluator and for the human progress score
alike, because the reweighted reference names a different winner. It falls to 0.09--0.23 for the three evaluators that pick $\pi_0$-FAST and
to 0.17--0.28 for the human progress score. Against the
reweighted references, the fixed full-data pick $\pi_0$-FAST gives up
0.13 to 0.28 of reference strength, the runner-up pick 0.24 to 0.62, and
SigLIP2-B/16's pick 1.8 to 2.5 (Table~\ref{tab:frozenref}).

\begin{table}[!htb]
\caption{Frozen-choice regret (session unit) and winner agreement under
fixed-selector targets (reference reweighted, evaluator unchanged), matched
cohort.}
\label{tab:frozen}
\begin{center}
\footnotesize
\setlength{\tabcolsep}{4pt}
\begin{tabular}{llccccc}
\toprule
& & \multicolumn{2}{c}{frozen pick, session unit} & \multicolumn{3}{c}{fixed-selector winner agreement}  \\
\cmidrule(lr){3-4}\cmidrule(lr){5-7}
evaluator & frozen pick & \stk{P(reference}{winner = pick)} & \stk{mean}{regret} & \stk{sites}{equal} & \stk{raters}{equal} & \stk{w/o}{dominant} \\
\midrule
RoboReward-4B & PG-diffusion & 0.033 & 0.182 & 0.228 & 0.153 & 0.149 \\
RoboReward-8B & $\pi_0$-FAST & 0.945 & 0.002 & 0.170 & 0.138 & 0.165 \\
Cosmos-Reason2-8B & PG-diffusion & 0.033 & 0.182 & 0.063 & 0.034 & 0.061 \\
Qwen2.5-VL-7B & PG-diffusion & 0.033 & 0.182 & 0.058 & 0.078 & 0.081 \\
InternVL3-8B & PG-diffusion & 0.033 & 0.182 & 0.101 & 0.138 & 0.096 \\
SigLIP2-B/16 & PG-binning & 0.000 & 3.125 & 0.001 & 0.001 & 0.000 \\
Qwen2.5-VL-72B & $\pi_0$-FAST & 0.945 & 0.002 & 0.089 & 0.183 & 0.124 \\
LLM-as-a-Verifier & $\pi_0$-FAST & 0.945 & 0.002 & 0.101 & 0.229 & 0.149 \\
human progress score & $\pi_0$-FAST & 0.945 & 0.002 & 0.197 & 0.278 & 0.171 \\
\bottomrule
\end{tabular}
\end{center}
\end{table}

\begin{table}[htbp]
\caption{Frozen pick against each reference. Each evaluator keeps the pick
it makes on all its sessions, and only the reference changes. Regret in
reference log-strength, mean and 95\% interval over 10{,}000 draws, matched
cohort. Evaluators with the same pick share a row.}
\label{tab:frozenref}
\begin{center}
\scriptsize
\setlength{\tabcolsep}{2.5pt}
\begin{tabular}{llcccc}
\toprule
frozen pick & evaluators & pooled & \stk{sites}{equal} & \stk{raters}{equal} & \stk{w/o}{dominant} \\
\midrule
$\pi_0$-FAST & \stk{RoboReward-8B, Qwen2.5-VL-72B,}{LLM-as-a-Verifier, human progress score} & \stk{0.002}{$[0.000, 0.034]$} & \stk{0.283}{$[0.000, 0.709]$} & \stk{0.219}{$[0.000, 0.702]$} & \stk{0.135}{$[0.000, 0.374]$} \\
PG-diffusion & \stk{RoboReward-4B, Cosmos-Reason2-8B,}{Qwen2.5-VL-7B, InternVL3-8B} & \stk{0.182}{$[0.000, 0.382]$} & \stk{0.352}{$[0.015, 0.755]$} & \stk{0.617}{$[0.121, 1.159]$} & \stk{0.235}{$[0.008, 0.472]$} \\
PG-binning & SigLIP2-B/16 & \stk{3.125}{$[2.794, 3.493]$} & \stk{1.763}{$[0.835, 3.238]$} & \stk{2.469}{$[1.552, 3.614]$} & \stk{2.464}{$[2.097, 2.886]$} \\
\bottomrule
\end{tabular}
\end{center}
\end{table}

Under the pooled reference, the $\pi_0$-FAST pick is within 0.2 of
the winner in 1.000 of draws, the PG-diffusion pick in 0.579, and
SigLIP2-B/16's pick in none. Under each reweighted target, the interval for the
PG-diffusion pick excludes zero, and the largest cost is 0.617
$[0.121, 1.159]$ when raters count equally. Under that weighting, however,
the fitted probability that $\pi_0$-FAST is preferred to PG-diffusion
is 0.606 $[0.472, 0.729]$, an interval that contains 0.5
(Table~\ref{tab:a3human}), and the $\pi_0$-FAST pick itself gives up
0.219 $[0.000, 0.702]$. The reference moved, so this case does not establish
that one pick costs more than the other.

\paragraph{Intervals for differences in winner agreement.} Winner agreement
is itself a probability over bootstrap draws, so a difference between two
evaluators needs a second level of resampling. We draw 200 outer resamples of
the sessions and, on each, 500 paired inner draws, and take the 95\% percentile
interval of the difference over the outer draws (Table~\ref{tab:dboot}). The
evaluator contrasts use 400 outer by 1{,}000 inner draws. For the two that also
have a 200 by 500 version, no endpoint moves by more than 0.053. The interval for each evaluator's own
winner agreement is also wide under this procedure
(Table~\ref{tab:headline}), for example 0.419 $[0.07, 0.91]$ for RoboReward-8B
and 0.795 $[0.20, 0.98]$ for LLM-as-a-Verifier. Every interval for a tested
difference contains zero. Given the small gaps between the leading policies and
this many sessions, the
differences in winner agreement reported in Section~\ref{sec:h1} are not
established.

A simulation checks this interval near ties. It keeps the audit's 2{,}553
sessions and their policy pairs. The true strengths are the frozen reference,
with the top policy moved to the second policy's strength plus a gap of 0,
0.05, the observed 0.176, or 0.4. Each session draws one latent (unobserved true) outcome from
the Bradley--Terry model at the true strengths. The simulated human reports it,
or a tie at the observed human tie rate (0.145). Each of two synthetic
evaluators ties at its own observed rate and otherwise reports the latent
outcome with probability $q$ and its reverse otherwise. We set $q$ so that its
half-credit accuracy (a tie against a decided session earns half credit) against the human equals the observed value (RoboReward-8B:
accuracy 0.750, tie rate 0.404, $q=0.934$; LLM-as-a-Verifier: 0.716, 0, 0.753).
Sharing the latent outcome makes both evaluators correlate with the human as
paired data do. The true winner agreement of each evaluator, and so the true
difference, is the average over 20{,}000 fresh simulated audits. Each of 200
datasets per gap then gets the full 400 by 1{,}000 double bootstrap. The
nominal 95\% interval for their difference covers the true difference in 0.96
to 1.00 of datasets (0.99 at the observed gap), so it is conservative. Intervals for a single evaluator's winner agreement
under-cover (0.84 to 0.88) only when the true value is near 1. The simulation
resamples sessions and does not check the rater and site units. These have 44
and 12 clusters, with one rater and site holding 53.7\% of sessions, so we read those columns as
sensitivity analyses and do not treat them as calibrated intervals.

Matching accuracy and tie rate does not fix how an evaluator errs on the
leading pair, so a second simulation targets it (at the observed gap, 200
datasets, 200 outer by 500 inner draws). A twin of each synthetic evaluator
keeps its accuracy and tie rate but aims its errors at the top. It reverses
the comparisons of the two strongest policies with probability 0.7, or turns a
loss of the runner-up into a win with probability 0.12 or 0.28 in every
session involving it. Its true
winner agreement falls by 0.11 to 0.18. The interval for the difference still
covers the truth in 0.980 to 0.995 of datasets, but it excludes zero in at
most 1\% of them. At this gap and sample size, the interval is valid but almost
powerless against such a loss. The estimated winner agreement also falls below
the true value (for example 0.59 against 0.76 for the RoboReward-8B-like
evaluator), so observed winner agreement understates the stability of a good
evaluator.

\begin{table}[htbp]
\caption{Double-bootstrap 95\% intervals for differences in winner agreement,
session unit. The readout and aggregation rows use each evaluator's own
sessions.}
\label{tab:dboot}
\begin{center}
\footnotesize
\begin{tabular}{ll}
\toprule
difference & 95\% interval \\
\midrule
LLM-as-a-Verifier $-$ InternVL3-8B (matched cohort) & $[-0.111, +0.864]$ \\
LLM-as-a-Verifier $-$ RoboReward-8B (matched cohort) & $[-0.284, +0.705]$ \\
LLM-as-a-Verifier $-$ RoboReward-4B (matched cohort) & $[-0.197, +0.826]$ \\
expected value $-$ discrete, RoboReward-4B & $[-0.244, +0.490]$ \\
expected value $-$ discrete, RoboReward-8B & $[-0.304, +0.514]$ \\
expected value $-$ discrete, Qwen2.5-VL-7B & $[-0.206, +0.532]$ \\
expected value $-$ discrete, InternVL3-8B & $[-0.338, +0.361]$ \\
expected value $-$ discrete, Cosmos-Reason2-8B & $[-0.402, +0.252]$ \\
mean score $-$ paired comparison, Qwen2.5-VL-72B & $[-0.150, +0.581]$ \\
mean score $-$ paired comparison, LLM-as-a-Verifier & $[-0.293, +0.550]$ \\
\bottomrule
\end{tabular}
\end{center}
\end{table}

\begin{table}[htbp]
\caption{The full audit of Table~\ref{tab:headline}: rank agreement and selection on the matched cohort (2{,}498
sessions), with measures as in Section~\ref{sec:measures}. $\tau$ with its
95\% paired bootstrap interval. \emph{Pick rank} is the reference rank of the evaluator's pick.
Winner agreement under three resampling units and three reweighted targets,
which reweight the evaluator too. The session column adds a nominal
double-bootstrap 95\% interval, and the first rows show the reference winner
under each target and how often it holds. Regret: mean selection regret
over resamples (res., upper)
and frozen-choice regret (frozen, lower), session unit.
Winner agreement is a stability diagnostic, and no difference in it
between evaluators is established (Appendix~\ref{app:full}). In the first
rows, PG-FAST-DROID and PG-FSQ are the PaliGemma variants with the DROID-trained FAST
tokenizer and with finite scalar quantization. $^{\ast}$API judge, 2{,}496
sessions. Its paired difference in winner agreement
with LLM-as-a-Verifier is $+0.139$ $[-0.106, +0.525]$ (Appendix~\ref{app:apijudge}).}
\label{tab:headlinefull}
\begin{center}
\small
\setlength{\tabcolsep}{1.5pt}\renewcommand{\arraystretch}{0.95}
\begin{tabular}{llcccccccr}
\toprule
& & & \multicolumn{3}{c}{resampling unit} & \multicolumn{3}{c}{reference target} & \\
\cmidrule(lr){4-6}\cmidrule(lr){7-9}
evaluator & \stk{$\tau$}{95\% CI} & \stk{pick}{rank} & session & rater & site & \stk{sites}{equal} & \stk{raters}{equal} & \stk{w/o}{dominant} & \stk{regret}{\tiny res./frozen} \\
\midrule
\emph{reference winner} & & & {\tiny $\pi_0$-FAST} & {\tiny $\pi_0$-FAST} & {\tiny $\pi_0$-FAST} & {\tiny PG-FAST-DROID} & {\tiny PG-FSQ} & {\tiny PG-FSQ} & \\
\emph{\quad holds in} & & & 0.945 & 0.690 & 0.692 & 0.449 & 0.530 & 0.536 & \\
\midrule
\multicolumn{10}{l}{\emph{original roster}} \\
RoboReward-4B & \stk{$+0.619$}{$[+0.143,+0.810]$} & 2 & \stk{0.325}{\tiny[0.04,0.87]} & 0.426 & 0.491 & 0.318 & 0.252 & 0.215 & \stk{0.131}{0.182} \\
RoboReward-8B & \stk{$+0.810$}{$[+0.238,+0.905]$} & 1 & \stk{0.419}{\tiny[0.07,0.91]} & 0.461 & 0.489 & 0.477 & 0.266 & 0.273 & \stk{0.097}{0.002} \\
Cosmos-Reason2-8B & \stk{$+0.619$}{$[+0.238,+0.905]$} & 2 & \stk{0.159}{\tiny[0.01,0.67]} & 0.059 & 0.049 & 0.088 & 0.234 & 0.102 & \stk{0.162}{0.182} \\
Qwen2.5-VL-7B & \stk{$+0.714$}{$[+0.333,+0.905]$} & 2 & \stk{0.299}{\tiny[0.04,0.88]} & 0.199 & 0.219 & 0.240 & 0.067 & 0.193 & \stk{0.122}{0.182} \\
InternVL3-8B & \stk{$+0.714$}{$[+0.238,+0.905]$} & 2 & \stk{0.169}{\tiny[0.01,0.77]} & 0.224 & 0.244 & 0.222 & 0.228 & 0.413 & \stk{0.158}{0.182} \\
SigLIP2-B/16 & \stk{$-0.714$}{$[-0.905,-0.238]$} & 7 & \stk{0.000}{\tiny[0.00,0.00]} & 0.002 & 0.002 & 0.005 & 0.082 & 0.001 & \stk{3.125}{3.125} \\
\midrule
\multicolumn{10}{l}{\emph{added configurations}} \\
Qwen2.5-VL-72B & \stk{$+0.714$}{$[+0.429,+1.000]$} & 1 & \stk{0.573}{\tiny[0.13,0.94]} & 0.445 & 0.462 & 0.133 & 0.303 & 0.198 & \stk{0.066}{0.002} \\
\stk{LLM-as-a-Verifier}{\tiny Qwen3.5-9B, 4 repeats} & \stk{$+0.810$}{$[+0.429,+1.000]$} & 1 & \stk{0.795}{\tiny[0.20,0.98]} & 0.616 & 0.571 & 0.382 & 0.246 & 0.247 & \stk{0.026}{0.002} \\
Claude Opus 5.5$^{\ast}$ & \stk{$+0.905$}{$[+0.524,+1.000]$} & 1 & 0.934 & 0.751 & 0.747 & 0.381 & 0.124 & 0.341 & \stk{0.003}{0.002} \\
\midrule
\emph{human progress} & \stk{$+0.905$}{$[+0.714,+1.000]$} & 1 & \stk{0.967}{\tiny[0.68,1.00]} & 0.858 & 0.833 & 0.725 & 0.715 & 0.633 & \stk{0.001}{0.002} \\
\bottomrule
\end{tabular}
\end{center}
\end{table}

\paragraph{Each evaluator's own sessions.} Table~\ref{tab:headlinefull} uses the
2{,}498 sessions every evaluator scored. Cosmos-Reason2-8B scored 2{,}545 sessions,
LLM-as-a-Verifier 2{,}506, and the others all 2{,}553. Table~\ref{tab:matched}
repeats the audit on each evaluator's own sessions, where the reference is
refit on the same sessions. The conclusions of Section~\ref{sec:results} hold.
One pick changes. On its full 2{,}553 sessions, RoboReward-4B selects the
reference winner, and its $\tau$ rises from $+0.619$ to $+0.810$. The change in
its selection comes from 2\% of the sessions. Those 55 sessions are the ones LLM-as-a-Verifier
(47) or Cosmos-Reason2-8B (8) could not score. They span 17 of the 21 policy pairs, 10
sites, and 15 raters, and the dominant rater supplies 45\% of them, against
54\% overall.

\begin{table}[!htb]
\caption{The audit of Table~\ref{tab:headlinefull} on each evaluator's own
sessions. No difference in winner agreement between evaluators is
established. The regret columns are as in Table~\ref{tab:headlinefull}.}
\label{tab:matched}
\begin{center}
\small
\setlength{\tabcolsep}{3pt}
\begin{tabular}{llcccccccr}
\toprule
& & & \multicolumn{3}{c}{resampling unit} & \multicolumn{3}{c}{reference target} & \\
\cmidrule(lr){4-6}\cmidrule(lr){7-9}
evaluator & \stk{$\tau$}{95\% CI} & \stk{pick}{rank} & session & rater & site & \stk{sites}{equal} & \stk{raters}{equal} & \stk{w/o}{dominant} & \stk{regret}{\tiny res./frozen} \\
\midrule
\emph{reference winner holds in} & & & 0.940 & 0.686 & 0.682 & 0.453 & 0.523 & 0.512 & \\
RoboReward-4B & \stk{$+0.810$}{$[+0.238,+0.905]$} & 1 & 0.398 & 0.519 & 0.567 & 0.359 & 0.269 & 0.279 & \stk{0.109}{0.002} \\
RoboReward-8B & \stk{$+0.714$}{$[+0.333,+0.905]$} & 1 & 0.422 & 0.485 & 0.524 & 0.485 & 0.269 & 0.298 & \stk{0.094}{0.002} \\
Cosmos-Reason2-8B & \stk{$+0.619$}{$[+0.238,+0.905]$} & 2 & 0.233 & 0.110 & 0.112 & 0.096 & 0.246 & 0.109 & \stk{0.133}{0.168} \\
Qwen2.5-VL-7B & \stk{$+0.714$}{$[+0.333,+0.905]$} & 2 & 0.392 & 0.247 & 0.262 & 0.230 & 0.063 & 0.205 & \stk{0.102}{0.179} \\
InternVL3-8B & \stk{$+0.714$}{$[+0.238,+0.905]$} & 2 & 0.205 & 0.231 & 0.271 & 0.201 & 0.236 & 0.414 & \stk{0.148}{0.179} \\
SigLIP2-B/16 & \stk{$-0.714$}{$[-0.905,-0.238]$} & 7 & 0.000 & 0.002 & 0.001 & 0.005 & 0.090 & 0.001 & \stk{3.134}{3.134} \\
Qwen2.5-VL-72B & \stk{$+0.714$}{$[+0.429,+0.905]$} & 1 & 0.591 & 0.529 & 0.519 & 0.115 & 0.309 & 0.184 & \stk{0.063}{0.002} \\
LLM-as-a-Verifier & \stk{$+0.810$}{$[+0.429,+1.000]$} & 1 & 0.827 & 0.661 & 0.614 & 0.387 & 0.250 & 0.258 & \stk{0.023}{0.001} \\
human progress score & \stk{$+0.905$}{$[+0.714,+1.000]$} & 1 & 0.954 & 0.850 & 0.821 & 0.691 & 0.706 & 0.616 & \stk{0.001}{0.002} \\
\bottomrule
\end{tabular}
\end{center}
\end{table}

\paragraph{Rank statistics in full.} Table~\ref{tab:full} gives Spearman's
$\rho$ (the Pearson correlation of the ranks) beside $\tau$, with the number of sessions and induced ties. An exact
permutation test of each $\tau$ against a uniformly random ranking of seven
policies gives one-sided $p$ of 0.0054 ($\tau=0.810$), 0.0151 (0.714), and
0.0345 (0.619). The smallest $\tau$ significant at 0.05 is 0.619. Bias-corrected
and accelerated bootstrap intervals are unreliable for a statistic that takes
22 values and often does not change when one session is removed, so we report
percentile intervals throughout.

\begin{table}[!htb]
\caption{Rank statistics, session unit, 10{,}000-draw paired session bootstrap.}
\label{tab:full}
\begin{center}
\footnotesize
\begin{tabular}{lrlrrr}
\toprule
evaluator & $\tau$ & 95\% CI & $\rho$ & sessions & ties \\
\midrule
RoboReward-4B & $+0.810$ & $[+0.238,+0.905]$ & $+0.893$ & 2{,}553 & 1{,}043 \\
\quad clean & $+0.714$ & $[+0.238,+0.905]$ & $+0.786$ & 1{,}839 & 748 \\
RoboReward-8B & $+0.714$ & $[+0.333,+0.905]$ & $+0.786$ & 2{,}553 & 1{,}031 \\
\quad clean & $+0.714$ & $[+0.238,+0.905]$ & $+0.786$ & 1{,}839 & 748 \\
Cosmos-Reason2-8B & $+0.619$ & $[+0.238,+0.905]$ & $+0.821$ & 2{,}545 & 1{,}052 \\
Qwen2.5-VL-7B & $+0.714$ & $[+0.333,+0.905]$ & $+0.857$ & 2{,}553 & 922 \\
InternVL3-8B  & $+0.714$ & $[+0.238,+0.905]$ & $+0.857$ & 2{,}553 & 1{,}434 \\
SigLIP2-B/16  & $-0.714$ & $[-0.905,-0.238]$ & $-0.821$ & 2{,}553 & 0 \\
Qwen2.5-VL-72B & $+0.714$ & $[+0.429,+0.905]$ & $+0.857$ & 2{,}553 & 1{,}227 \\
\bottomrule
\end{tabular}
\end{center}
\end{table}

\paragraph{Benchmark error and ranking.} Three audited evaluators appear on
RoboRewardBench (RoboReward's leaderboard), whose mean absolute error (MAE) against human progress labels
differs by a factor of 1.8 among them (0.665, 0.845, 1.172). Their $\tau$
cannot be separated (paired $\Delta\tau$ intervals all contain zero, and the
smallest detectable difference at 80\% power is 0.46 to 0.56), so this audit
cannot tell whether benchmark error predicts ranking fidelity.

\section{Decisiveness}
\label{app:decisive}
\label{app:overconf}

\begin{table}[htbp]
\caption{Decisiveness. Pairwise accuracy scores a session 1 when evaluator and
reference make the same call (including both tying), 0.5 when exactly one
ties, and 0 for opposite calls. Brackets are 95\% paired session-bootstrap
intervals. For the two proportions, Wilson intervals agree with them to within
0.002. The reference is directional in 85.5\% of sessions (1{,}101 A, 1{,}081
B, 371 ties). \emph{Both commit}: neither evaluator nor reference ties. Baselines for the half-credit accuracy: always tie 0.573, coin
flip 0.500.}
\label{tab:decisive}
\begin{center}
\footnotesize
\setlength{\tabcolsep}{4pt}
\begin{tabular}{lcccc}
\toprule
evaluator & non-tie rate & \stk{accuracy}{(half credit)} & \stk{sessions where}{both commit} & \stk{accuracy where}{both commit} \\
\midrule
RoboReward-4B & 0.591 $[0.572, 0.611]$ & 0.733 $[0.721, 0.746]$ & 1{,}380 & 0.844 $[0.824, 0.863]$ \\
RoboReward-8B & 0.596 $[0.577, 0.616]$ & 0.750 $[0.738, 0.763]$ & 1{,}396 & 0.870 $[0.853, 0.888]$ \\
Cosmos-Reason2-8B & 0.587 $[0.567, 0.606]$ & 0.667 $[0.653, 0.680]$ & 1{,}317 & 0.749 $[0.725, 0.772]$ \\
Qwen2.5-VL-7B & 0.639 $[0.620, 0.658]$ & 0.706 $[0.693, 0.719]$ & 1{,}452 & 0.795 $[0.775, 0.816]$ \\
InternVL3-8B & 0.438 $[0.419, 0.458]$ & 0.650 $[0.638, 0.663]$ & 995 & 0.761 $[0.734, 0.787]$ \\
SigLIP2-B/16 & 1.000 $[1.000, 1.000]$ & 0.432 $[0.414, 0.450]$ & 2{,}182 & 0.420 $[0.400, 0.441]$ \\
Qwen2.5-VL-72B & 0.519 $[0.500, 0.539]$ & 0.711 $[0.699, 0.723]$ & 1{,}203 & 0.845 $[0.825, 0.866]$ \\
LLM-as-a-Verifier & 1.000 & 0.716 & --- & 0.753 \\
\bottomrule
\end{tabular}
\end{center}
\end{table}

Table~\ref{tab:decisive} reports how often each evaluator commits to a
preference and how accurate it is. Discrete evaluators tie often. InternVL3-8B ties on 56\% of sessions and the 72B judge on
48\%. The 72B judge answers 1 or 5 on 77\% of episodes and uses the middle of the scale
on 5\%. SigLIP2-B/16 never ties and scores 0.432 in half-credit accuracy (0.420 where
both commit), the pairwise counterpart of its negative $\tau$. High pairwise accuracy does not imply
good selection. Over all the sessions each scored, RoboReward-8B's half-credit
accuracy exceeds LLM-as-a-Verifier's (0.750 against 0.716), yet it recovers the
reference winner far less often.

\paragraph{Confident ordering of pairs the reference cannot order.} Every
evaluator orders at least one of the five ambiguous reference pairs with at
least 95\% bootstrap probability: RoboReward-4B 3 of 5, RoboReward-8B 2,
Cosmos-Reason2-8B 2 of 4 (its scored sessions leave four ambiguous pairs), Qwen2.5-VL-7B
2, InternVL3-8B 1, SigLIP2-B/16 2, Qwen2.5-VL-72B 1, and LLM-as-a-Verifier 1 of 4. This is a difference
in decisiveness between evaluator and reference, and it does not show which
ordering is correct.

\section{Readout and aggregation}
\label{app:ev}
\label{app:a2new}
\label{app:meanscore}

An evaluator's selection depends on two choices made after the model runs:
how an answer becomes a score (the readout) and how scores become a ranking
(the aggregation). This section varies each with the model held fixed.

\paragraph{Expected-value readout.} For each registered judge with a 1--5
answer we re-ran the campaign input (same checkpoint, prompt, frames, decoder,
and kernel), fed the model its own answer prefix, and read the next-token
distribution over the digits 1 to 5. The score is the expectation
$\sum_k k\,p_k$ of the renormalized distribution, where $p_k$ is the
probability of digit $k$. For Cosmos-Reason2-8B, the
distribution is read at the answer digit after its reproduced
chain-of-thought. The most likely digit equals the recorded campaign score on all
5{,}106 episodes for each of the four short-answer judges and on all 5{,}098
episodes the campaign parsed for Cosmos-Reason2-8B. The two readouts thus differ only in how
the same distribution is turned into a number. Table~\ref{tab:ev} compares
them on the same resamples.

\begin{table}[htbp]
\caption{Discrete (most likely digit) and expected-value readouts of the same
model outputs, session unit. $\Delta$: expected value minus discrete, paired
over the same draws. \emph{Only one agrees}: draws in which exactly one
readout picks the reference winner, counted for each readout (EV: expected value). \emph{Tie
resolution}: of the sessions the discrete readout ties but the raters decide,
how many the expected value decides as the raters did. The expected value
removes nearly all ties. The discrete tie rates are 41\%, 40\%, 36\%, 56\%, and
41\% in row order. Bold: the readout with the higher winner agreement.}
\label{tab:ev}
\begin{center}
\footnotesize
\setlength{\tabcolsep}{3pt}
\begin{tabular}{lcccccc}
\toprule
& \multicolumn{2}{c}{$\tau$} & \multicolumn{2}{c}{winner agreement} & & \\
\cmidrule(lr){2-3}\cmidrule(lr){4-5}
judge & discrete & \stk{$\Delta$}{\relax[95\% CI]} & discrete & \stk{expected}{value} & \stk{only one agrees}{(EV / discrete)} & \stk{tie}{resolution} \\
\midrule
RoboReward-4B & $+0.810$ & \stk{$-0.190$}{$[-0.286,+0.286]$} & 0.398 & \textbf{0.521} & 1{,}997 / 772 & 540 / 802 \\
RoboReward-8B & $+0.714$ & \stk{$-0.095$}{$[-0.286,+0.286]$} & 0.422 & \textbf{0.602} & 2{,}460 / 655 & 531 / 786 \\
Qwen2.5-VL-7B & $+0.714$ & \stk{$+0.095$}{$[-0.286,+0.381]$} & 0.392 & \textbf{0.633} & 2{,}905 / 489 & 460 / 730 \\
InternVL3-8B & $+0.714$ & \stk{$-0.190$}{$[-0.381,+0.286]$} & \textbf{0.205} & 0.145 & 652 / 1{,}253 & 774 / 1{,}187 \\
Cosmos-Reason2-8B & $+0.619$ & \stk{$+0.286$}{$[-0.286,+0.381]$} & \textbf{0.233} & 0.165 & 515 / 1{,}190 & 502 / 859 \\
\bottomrule
\end{tabular}
\end{center}
\end{table}

Under session resampling, the expected value raises winner agreement for
three of the five judges (Qwen2.5-VL-7B from 0.392 to 0.633) and lowers it for
two, while $\tau$ moves the other way for three.
Under rater and site resampling the direction is the same. The expected value
raises winner agreement for RoboReward-4B (0.519 to 0.621 by rater, 0.567 to
0.646 by site), RoboReward-8B (0.485 to 0.585, 0.524 to 0.600), and
Qwen2.5-VL-7B (0.247 to 0.509, 0.262 to 0.496), and lowers it for InternVL3-8B
and Cosmos-Reason2-8B. For Cosmos-Reason2-8B, the expected value raises $\tau$ to $+0.905$ under all
three units while lowering winner agreement. A continuous readout changes
selection and rank agreement by different amounts and often in different
directions.

\paragraph{Inside LLM-as-a-Verifier.} The same recorded run can be read two
ways: the continuous expectation over answer-token probabilities, or the most
likely answer letter. On the 2{,}419 sessions where both readings exist, the
continuous reading gives $\tau=+0.810$ $[+0.524,+1.000]$ and winner agreement
0.878. The discrete reading gives $\tau=+0.524$ $[+0.238,+0.905]$, winner
agreement 0.681, and ties on 69\% of sessions. RoboReward-4B reaches 0.425 on
the same episodes. The paired $\tau$ difference, $-0.286$ $[-0.571,+0.286]$,
contains zero, so readout resolution may explain this configuration's high winner
agreement, but the data do not establish it.

\paragraph{Mean score instead of paired comparison.} The registered
aggregation compares the two episodes of each session, which holds the task
fixed. Table~\ref{tab:meanscore} ranks policies by their mean episode score
instead, on the same sessions and resamples. The mean score lowers $\tau$ for
every evaluator with positive $\tau$, including the human progress score
($+0.905$ to $+0.429$), except Qwen2.5-VL-72B, whose $\tau$ is unchanged. It
ignores which policy each episode faced on which task. Under it,
five of the nine rows of Table~\ref{tab:meanscore} no longer outperform a random ranking by exact permutation test.
The paired comparison gives the higher observed rank agreement for most
configurations in this audit. Selection moves the other
way for evaluators with many ties or extreme answers. Their winner agreement rises
for Qwen2.5-VL-72B (0.591 to 0.889), LLM-as-a-Verifier (0.827 to 0.915),
Cosmos-Reason2-8B (0.233 to 0.415), and Qwen2.5-VL-7B (0.392 to 0.401), but regret falls
only for the first two (0.063 to 0.013 and 0.023 to 0.011). For Cosmos-Reason2-8B and
Qwen2.5-VL-7B, regret rises slightly. By the decision criterion, mean score is the
better rule for Qwen2.5-VL-72B and LLM-as-a-Verifier. But the double-bootstrap intervals of
these changes contain zero (Table~\ref{tab:dboot}), and mean scores are exposed
to the task mix that pairing controls. Neither rule is established as better,
which is why the report card states the rule.

\begin{table}[htbp]
\caption{Induced-preference Bradley--Terry (registered) against mean score per
policy, session unit, same sessions and resamples. Pick: reference rank of the
evaluator's best policy.}
\label{tab:meanscore}
\begin{center}
\footnotesize
\setlength{\tabcolsep}{3pt}
\begin{tabular}{lrcrcccrcr}
\toprule
& & \multicolumn{4}{c}{paired comparison (Bradley--Terry)} & \multicolumn{4}{c}{mean score} \\
\cmidrule(lr){3-6}\cmidrule(lr){7-10}
evaluator & ties & $\tau$ & agree & pick & regret & $\tau$ & agree & pick & regret \\
\midrule
RoboReward-4B & 0.409 & $+0.810$ & 0.398 & 1 & 0.109 & $+0.429$ & 0.319 & 5 & 0.161 \\
RoboReward-8B & 0.404 & $+0.714$ & 0.422 & 1 & 0.094 & $+0.429$ & 0.288 & 5 & 0.169 \\
Cosmos-Reason2-8B & 0.413 & $+0.619$ & 0.233 & 2 & 0.133 & $+0.524$ & 0.415 & 1 & 0.136 \\
Qwen2.5-VL-7B & 0.361 & $+0.714$ & 0.392 & 2 & 0.102 & $+0.619$ & 0.401 & 2 & 0.109 \\
InternVL3-8B & 0.562 & $+0.714$ & 0.205 & 2 & 0.148 & $+0.333$ & 0.032 & 2 & 0.201 \\
SigLIP2-B/16 & 0.000 & $-0.714$ & 0.000 & 7 & 3.134 & $-0.810$ & 0.000 & 7 & 3.048 \\
Qwen2.5-VL-72B & 0.481 & $+0.714$ & 0.591 & 1 & 0.063 & $+0.714$ & 0.889 & 1 & 0.013 \\
LLM-as-a-Verifier & 0.000 & $+0.810$ & 0.827 & 1 & 0.023 & $+0.619$ & 0.915 & 1 & 0.011 \\
human progress score & 0.195 & $+0.905$ & 0.954 & 1 & 0.001 & $+0.429$ & 0.864 & 1 & 0.018 \\
\bottomrule
\end{tabular}
\end{center}
\end{table}

\paragraph{Combining evaluators.} A stacked re-scoring learns a weighted
combination of the six registered evaluators' scores (13 features, pairwise
logistic regression with a ridge penalty, which shrinks the weights toward zero) under leave-one-policy-out
cross-validation. Only the six pairs that involve the held-out policy are
unseen by the fit, so we score each fold on those pairs alone. Concordance
with the reference is $+0.762$ $[+0.381,+0.952]$, against $+0.810$ for
RoboReward-4B (paired difference $-0.048$ $[-0.238,+0.429]$). The combination
picks the reference winner in 2 of 7 folds. An equal-weight mean of the six
z-scored evaluators, with nothing fitted, gives $\tau=+0.619$ and picks the
runner-up. Combining these evaluators does not improve on the best single one
at this sample size.

\section{Implementation sensitivity}
\label{app:env}
\label{app:a2b}
\label{app:b2}

\paragraph{Noise floors.} Table~\ref{tab:noise} re-runs a 64-episode shard (a fixed
subset of episodes) of each evaluator under an equally valid configuration: the same checkpoint,
prompt, decoder, and decoded pixels, with one axis changed. In exact
arithmetic the two runs would agree, so any difference comes from the order of
floating-point operations. A same-environment
control across two nodes gives 64/64 byte-identical scores and text, so every
change below is caused by the named axis, meaning the setting that was
changed. A noise floor must name its axis because the axis sets its size.
InternVL3-8B moves 1.6\% under a torch-version change and 17.2\% under an
attention-kernel change. Cosmos-Reason2-8B, which writes a chain-of-thought before its
answer, moves most. Of its 64 recorded scores, 21 change (32.8\%). Of these, 13
only switch the answer format between ``ANSWER: 5'' and a bare ``5'', which the
widened parse rule reads identically, and 8 (12.5\%) change the verdict. On a
larger 1{,}024-episode sample the verdict changes on 23.1\% of episodes. A small
numerical difference early in a long generation can change the rest of the
reasoning, as reported for reasoning models in text \citep{llmnondeterminism}. In one episode (task:
rotate a bottle by 90 degrees) the two chains agree on the first sentence and
then describe different videos. Under one torch version: ``the robot arm moved
towards the bottle, adjusted its position, made contact, and then lifted it
slightly off the couch while maintaining grip'', score 2. Under the other:
``the robot arm moves towards the bottle but doesn't make contact or
manipulate it'', score 1. The pixels are identical, so the divergence is in what
the model reports perceiving.

\begin{table}[htbp]
\caption{Noise floors: share of 64 episode scores that change. The bracket
counts scores that stayed identical. Sdpa and eager are PyTorch's fused and
plain attention implementations.}
\label{tab:noise}
\begin{center}
\small
\begin{tabular}{lll}
\toprule
evaluator & torch 2.11 vs.\ 2.9.1 & attention sdpa vs.\ eager \\
\midrule
Cosmos-Reason2-8B & 12.5\% verdicts (32.8\% incl.\ format) & not measured \\
Qwen2.5-VL-7B     & 4.7\% (61/64)            & not measured \\
InternVL3-8B      & 1.6\% (63/64)            & \textbf{17.2\% (53/64)} \\
RoboReward-4B     & 0\% (64/64, text too)    & not measured \\
RoboReward-8B     & 0\% (64/64, text too)    & not measured \\
SigLIP2-B/16      & 39.1\%, all by $\leq2.5\times10^{-8}$; no preference flips & not measured \\
\bottomrule
\end{tabular}
\end{center}
\end{table}

For InternVL3-8B we also separated checkpoint conversion from kernel. The
converted checkpoint matches the published one tensor for tensor (all 637
tensors byte-identical by content hash, plus 48 fused attention tensors that
appear as their three slices). The attention kernel accounts for about
three quarters of the difference between the two inference paths.

\paragraph{Measured reruns.} Two evaluators were re-scored in full or in part
under the second configuration. Table~\ref{tab:rerun} separates the levels at
which a change can appear. InternVL3-8B's full rerun changes 14.6\% of episode
scores and 18.1\% of session outcomes, but most of those are ties forming or
breaking. Only 1.4\% of sessions reverse, one adjacent pair of policies
exchanges ranks, and the winner does not change. For Cosmos-Reason2-8B, a full rerun would
cost about 69 L40S-hours. A 1{,}024-episode sample stratified by policy changes
23.1\% of scores, but its campaign scores already give a different winner than
the full set, so the sample cannot settle the winner question.

\begin{table}[htbp]
\caption{Measured reruns under an equally valid configuration, by the level at
which the change appears.}
\label{tab:rerun}
\begin{center}
\small
\begin{tabular}{lrr}
\toprule
level & \stk{InternVL3-8B,}{attention kernel, full} & \stk{Cosmos-Reason2-8B,}{torch version, sample} \\
\midrule
episode scores changed & 747 / 5{,}105 (14.6\%) & 236 / 1{,}021 (23.1\%) \\
session outcomes changed & 463 / 2{,}552 (18.1\%) & --- \\
\quad of which a tie formed or broke & 428 (16.8\%) & --- \\
\quad of which A and B reversed & 35 (1.4\%) & --- \\
adjacent rank exchanges & 1 & --- \\
$\Delta\tau$ [95\% CI] & $-0.095$ $[-0.190, +0.381]$ & $-0.095$ $[-0.476, +0.381]$ \\
winner changed & no & not determinable \\
\bottomrule
\end{tabular}
\end{center}
\end{table}

\paragraph{A sensitivity scenario.} This scenario asks how far the measured per-episode
changes could move a leaderboard. We apply each evaluator's 64-episode
transition matrix (how often each score changed to each other score) independently to every episode and refit (10{,}000
replicates). For InternVL3-8B on the attention axis the scenario gives a winner change in
0.281 of replicates. It assumes independent perturbations, treats a transition
matrix estimated from 64 episodes as known, and holds unseen scores fixed. The
data do not support these assumptions. It also overstated InternVL3-8B's measured
outcome, because in the full rerun the winner did not change. The Cosmos-Reason2-8B scenario used
recorded scores that include answer-format changes, so we do not report it.

\paragraph{LLM-as-a-Verifier's own noise floor.}
\label{app:llmvnoise}
On a 64-episode shard, rerunning with nothing changed flips 2 of 31 induced
preferences (6.5\%) and the attention-kernel swap flips 4 of 31 (12.9\%).
With eight repeats instead of four the replicate correlation rises from 0.954
to 0.977, but the flips remain (2 of 32, and 3 of 32). They sit in sessions whose
two scores are close.

\paragraph{Three complete runs.} We reran the configuration twice more on all
5{,}106 episodes, with identical inputs (prompt digests, decoded pixels, and
frame indices match on every episode) and only the sampling randomness
changed. Episode scores correlate at Pearson $r=0.953$ to $0.959$ between runs, and
9.3\% to 10.2\% of induced preferences reverse. The selection is stable
(Table~\ref{tab:llmvruns}). Every run picks $\pi_0$-FAST, the reference
winner, under every resampling unit, and the original run has the lowest
winner agreement of the three, so the value in the main tables is the most
conservative.

\begin{table}[htbp]
\caption{LLM-as-a-Verifier in three independent complete runs, own sessions.}
\label{tab:llmvruns}
\begin{center}
\footnotesize
\setlength{\tabcolsep}{4pt}
\begin{tabular}{llcccc}
\toprule
unit & run & $\tau$ & pick & winner agreement & mean regret \\
\midrule
session & original & $+0.810$ & $\pi_0$-FAST & 0.827 & 0.023 \\
 & rerun 1 & $+0.810$ & $\pi_0$-FAST & 0.863 & 0.017 \\
 & rerun 2 & $+0.905$ & $\pi_0$-FAST & 0.916 & 0.009 \\
rater & original & $+0.810$ & $\pi_0$-FAST & 0.661 & 0.052 \\
 & rerun 1 & $+0.810$ & $\pi_0$-FAST & 0.759 & 0.031 \\
 & rerun 2 & $+0.905$ & $\pi_0$-FAST & 0.722 & 0.037 \\
site & original & $+0.810$ & $\pi_0$-FAST & 0.614 & 0.053 \\
 & rerun 1 & $+0.810$ & $\pi_0$-FAST & 0.717 & 0.036 \\
 & rerun 2 & $+0.905$ & $\pi_0$-FAST & 0.712 & 0.034 \\
\bottomrule
\end{tabular}
\end{center}
\end{table}

\section{More policies: the inclusion threshold}
\label{app:thresholds}

We scored both episodes of the 731 sessions outside the seven-policy
reference with all eight evaluators, each under its original configuration, and refit reference and evaluators on the sessions that compare
two policies meeting each rule. The seven-policy numbers reproduce the
campaign exactly. With all fifteen policies the reference uses a small ridge
penalty. Seven policies have too few comparisons for a maximum
likelihood fit (343 of 10{,}000 draws separate, i.e. a policy wins or loses all its comparisons,
so the fit has no finite solution). Its winner has only 58 episodes and holds
in only 0.667 of draws, so that reference is too thin to audit against.
Table~\ref{tab:threshfull} gives every evaluator under each rule.

\begin{table}[!htb]
\caption{Evaluators under each inclusion rule, session unit.}
\label{tab:threshfull}
\begin{center}
\footnotesize
\setlength{\tabcolsep}{3pt}
\begin{tabular}{llrlcrl}
\toprule
rule & evaluator & sessions & \stk{$\tau$}{\relax[95\% CI]} & \stk{winner}{agreement} & regret & pick \\
\midrule
$\geq300$ & RoboReward-4B & 3{,}087 & \stk{$+0.857$}{$[+0.286,+0.857]$} & 0.444 & 0.113 & $\pi_{0.5}$ \\
 & RoboReward-8B & 3{,}087 & \stk{$+0.857$}{$[+0.357,+0.857]$} & 0.531 & 0.084 & $\pi_{0.5}$ \\
 & Cosmos-Reason2-8B & 3{,}077 & \stk{$+0.500$}{$[+0.143,+0.786]$} & 0.098 & 0.223 & PG-diffusion \\
 & Qwen2.5-VL-7B & 3{,}087 & \stk{$+0.714$}{$[+0.286,+0.857]$} & 0.413 & 0.134 & PG-diffusion \\
 & InternVL3-8B & 3{,}087 & \stk{$+0.714$}{$[+0.357,+0.929]$} & 0.579 & 0.077 & $\pi_{0.5}$ \\
 & Qwen2.5-VL-72B & 3{,}087 & \stk{$+0.714$}{$[+0.429,+0.929]$} & 0.412 & 0.101 & $\pi_0$-FAST \\
 & LLM-as-a-Verifier & 3{,}022 & \stk{$+0.786$}{$[+0.357,+0.857]$} & 0.197 & 0.128 & $\pi_0$-FAST \\
 & SigLIP2-B/16 & 3{,}087 & \stk{$-0.357$}{$[-0.500,+0.071]$} & 0.000 & 3.309 & PG-binning \\
\midrule
all & RoboReward-4B & 3{,}284 & \stk{$+0.276$}{$[+0.124,+0.771]$} & 0.439 & 0.631 & \texttt{dreaming\_zebra} \\
 & RoboReward-8B & 3{,}284 & \stk{$+0.543$}{$[+0.238,+0.810]$} & 0.686 & 0.245 & \texttt{dreaming\_zebra} \\
 & Cosmos-Reason2-8B & 3{,}274 & \stk{$+0.562$}{$[+0.143,+0.752]$} & 0.567 & 0.452 & \texttt{dreaming\_zebra} \\
 & Qwen2.5-VL-7B & 3{,}284 & \stk{$+0.714$}{$[+0.181,+0.810]$} & 0.548 & 0.461 & \texttt{dreaming\_zebra} \\
 & InternVL3-8B & 3{,}284 & \stk{$+0.257$}{$[+0.067,+0.714]$} & 0.380 & 0.808 & \texttt{floppy\_bagel\_90k} \\
 & Qwen2.5-VL-72B & 3{,}284 & \stk{$+0.657$}{$[+0.200,+0.790]$} & 0.665 & 0.323 & \texttt{dreaming\_zebra} \\
 & LLM-as-a-Verifier & 3{,}214 & \stk{$+0.657$}{$[+0.219,+0.790]$} & 0.568 & 0.413 & \texttt{dreaming\_zebra} \\
 & SigLIP2-B/16 & 3{,}284 & \stk{$-0.219$}{$[-0.486,+0.143]$} & 0.054 & 2.005 & \texttt{floppy\_bagel\_90k} \\
\bottomrule
\end{tabular}
\end{center}
\end{table}

\paragraph{Six policies: the far-worst policy removed.} The seven-policy
reference places PG-binning far below the rest (log-strength $-2.47$
against $+0.11$ to $+0.65$). To see how much rank agreement comes from
separating that one policy, we refit on the 1{,}999 sessions that compare two
of the other six. The $\tau$ point estimates of the seven positive evaluators
barely move ($+0.600$ to $+0.733$, against $+0.619$ to $+0.810$), but their
intervals widen, and three now contain zero (RoboReward-4B, InternVL3-8B, and
Cosmos-Reason2-8B). No pick changes, and winner agreement stays between 0.231 and 0.721.
The agreement therefore holds among the six competitive policies, but part of its
statistical certainty came from the worst one. SigLIP2-B/16 now picks $\pi_0$, the
worst of the six, with a regret of 0.47.

\section{Controls}
\label{app:blind}
\label{app:a1new}

\paragraph{Label leakage.} RoboReward's training set includes
RoboArena episodes with their human progress scores mapped to its 1--5 scale
(Section~4.1 of \citealp{roboreward}). 1{,}322 of our 5{,}106 episodes are in
that set, so on those episodes RoboReward was trained on the labels whose
companion preferences form the reference. We report RoboReward on the 1{,}839
sessions with both episodes unseen. Those sessions are not a random subset.
The excluded 714 sessions come almost entirely from the other raters (12 of
them from the dominant contributor). The dominant contributor's share therefore rises
from 53.7\% to 73.8\% in the clean cohort, and the clean reference depends
even more on one rater. Clean rows are therefore compared with a different
reference, and differences between clean and full rows cannot be read as a
decontamination effect. Even the clean episodes share the rater pool whose
rubric RoboReward learned. Table~\ref{tab:cleanall} gives every evaluator on
these sessions.

\begin{table}[htbp]
\caption{All evaluators on the 1{,}839 sessions with both episodes outside
RoboReward's training data. The reference is refit on the same sessions.
Session unit unless stated.}
\label{tab:cleanall}
\begin{center}
\footnotesize
\setlength{\tabcolsep}{4pt}
\begin{tabular}{lrcccc}
\toprule
evaluator & sessions & $\tau$ & pick (rank) & winner agreement & mean regret \\
\midrule
RoboReward-4B & 1{,}839 & $+0.714$ & 1 & 0.682 & 0.086 \\
RoboReward-8B & 1{,}839 & $+0.714$ & 1 & 0.692 & 0.081 \\
Cosmos-Reason2-8B & 1{,}834 & $+0.619$ & 2 & 0.207 & 0.231 \\
Qwen2.5-VL-7B & 1{,}839 & $+0.714$ & 1 & 0.534 & 0.127 \\
InternVL3-8B & 1{,}839 & $+0.619$ & 2 & 0.241 & 0.230 \\
SigLIP2-B/16 & 1{,}839 & $-0.524$ & 7 & 0.000 & 3.727 \\
Qwen2.5-VL-72B & 1{,}839 & $+0.714$ & 1 & 0.592 & 0.105 \\
LLM-as-a-Verifier & 1{,}811 & $+0.810$ & 1 & 0.604 & 0.103 \\
human progress score & 1{,}839 & $+0.810$ & 1 & 0.994 & 0.000 \\
\bottomrule
\end{tabular}
\end{center}
\end{table}

\paragraph{The human progress score as an evaluator.} RoboArena records a
per-episode progress score beside each preference. Passing it through the same
pipeline shows what the audit reports for a score that comes from the raters
themselves. It recovers the reference ($\tau=+0.905$ $[+0.714, +1.000]$, winner
agreement 0.954). The coarser binary success flag, which ties on 86\% of
sessions, still reaches $\tau=+0.619$. Score and preference come from the same
rater in the same sitting and agree on 94.1\% of sessions. The control shows
that the aggregation can rebuild the reference from a consistent per-episode
score. It cannot tell whether the evaluators err from low accuracy or because
they judge a different criterion. The rater watched the robot with full
information, while each evaluator sees one exterior camera. A
human rating from the evaluators' input would separate the two, but we did not run
it.

\paragraph{Blind runs cannot measure a language prior here.} Each registered
evaluator also ran with no pixels, to measure its language prior (a
preference from the instruction text alone). Both episodes in a RoboArena session share
one instruction, so the two blind prompts are byte-identical, every blind
run ties every session it scored, and $\tau$ is undefined by construction. The
identical prompts also give a large determinism check. In the InternVL3-8B and
Qwen2.5-VL-72B blind runs, greedy decoding returned identical text for both
prompts of all 2{,}553 sessions. A duration-only control
(longer episode preferred) is informative on only 488 sessions, because 2{,}063
of the 2{,}065 equal-duration pairs both hit the 399-second recording limit. It
gives $\tau=+0.238$ $[-0.238,+0.429]$ (the opposite sign gives $-0.238$).
Whether language priors carry ranking signal remains~open.

\begin{table}[htbp]
\caption{Frame confounds for the two frame-fed evaluators: the frames in order, shuffled, and the first frame alone.}
\label{tab:a3}
\begin{center}
\small
\begin{tabular}{llrll}
\toprule
evaluator & frames & $\tau$ & 95\% CI & winner \\
\midrule
InternVL3-8B & 8, in order    & $+0.714$ & $[+0.238,+0.905]$ & PG-diffusion \\
InternVL3-8B & 8, shuffled    & $+0.714$ & $[+0.238,+0.905]$ & PG-diffusion \\
InternVL3-8B & first only     & $-0.524$ & $[-0.714,+0.429]$ & $\pi_0$ \\
\midrule
SigLIP2-B/16 & 3, in order    & $-0.714$ & $[-0.905,-0.238]$ & PG-binning \\
SigLIP2-B/16 & 3, shuffled    & $-0.714$ & $[-0.905,-0.238]$ & PG-binning \\
SigLIP2-B/16 & first only     & $+0.524$ & $[-0.048,+0.810]$ & $\pi_0$-FAST \\
\bottomrule
\end{tabular}
\end{center}
\end{table}

\paragraph{Frame order and a single frame.} The confound runs repeat the two
\emph{frame-fed} evaluators, which receive sampled frames rather than video,
with the first frame only or with shuffled frames. For these two evaluators,
shuffling frame order leaves the ranking unchanged although it changes 18.2\%
of InternVL3-8B's scores (Table~\ref{tab:a3}). SigLIP2-B/16's score is a mean over
frames, so shuffling cannot change it, and its shuffled row checks the
implementation. A single early frame removes
agreement without reversing it, because neither single-frame interval excludes zero.
For SigLIP2-B/16 the reversal appears only with the later frames. One explanation
consistent with this is that the cosine similarity rewards frames that still look like
the instruction's scene before the robot has disturbed it, and a policy that
barely acts leaves the scene undisturbed. The control does not identify this mechanism.

\section{Published correlations}
\label{app:b1}
\label{app:h3}

\begin{figure}[!htb]
\begin{center}
\includegraphics[width=\linewidth]{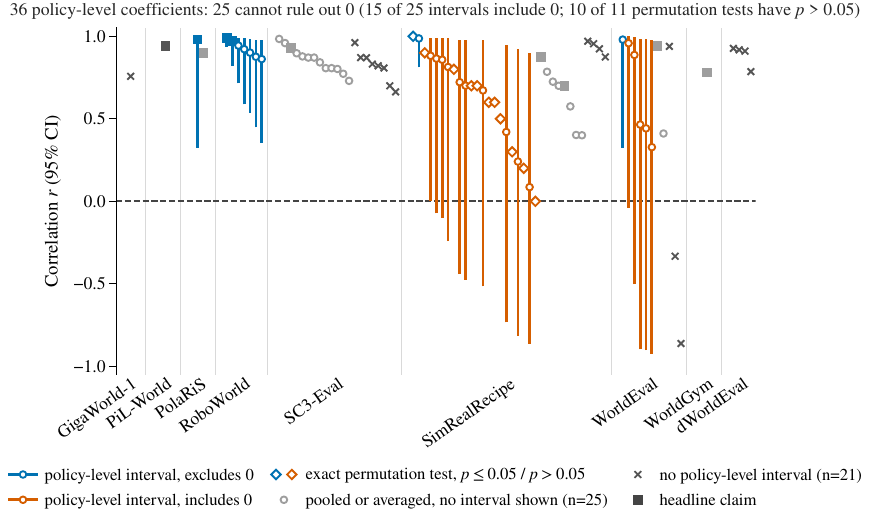}
\end{center}
\caption{Every correlation with real outcomes recovered from nine
evaluator papers, by paper (filled squares: values the papers
highlight). Colored bars are 95\% intervals for correlations over independent
policies, blue if the interval excludes zero and orange otherwise.
Diamonds are exact permutation tests from printed rankings. Grey circles
pool over cells (one policy on one task) and get no interval. Crosses have no
policy-level interval. Of the 36 policy-level coefficients, 25 cannot
rule out zero (15 intervals contain zero, and 10 permutation tests have
$p>0.05$).}
\label{fig:fisherz}
\end{figure}

We collected every correlation between an evaluator or simulator and real
outcomes that nine papers report as a result
\citep{worldeval,worldgym,polaris,sc3eval,roboworld,dworldeval,pilworld,gigaworld,simrealrecipe},
82 coefficients in total. Summary values over other coefficients, such as a worst case
across environments, are not counted separately. For each we identified what it correlates across and assigned one of three
classes (Table~\ref{tab:b1counts}). Only a correlation across independent
policies speaks to generalization across policies. Figure~\ref{fig:fisherz} shows every
coefficient with its interval.

\paragraph{Two inferential questions.} A correlation over policies asks
whether the evaluator tracks real performance beyond the policies tested. Its
effective sample size is the number of independent policies. Our audit asks a
different question, namely how uncertain the selection among a fixed set of
candidates is because of finite evaluation data. Here the resolution comes
from the comparisons. A small candidate set limits the first question but not the
second, because a few fixed policies can be ordered confidently with enough
comparisons. Coefficients pooled over task--policy cells still inform the
order of the evaluated candidates, but they do not establish generalization to new
policies.

\paragraph{Claims of each paper.} The papers use their coefficients for
different claims (Table~\ref{tab:claims}). Only RoboWorld states its result as
a property of policy ranking in general: ``world-model rollouts can approximate
real-world policy rankings''. Five papers test fixed candidates, tasks, or
environments and describe the result in general terms, for example ``a
reliable proxy for real-world robot evaluation'' (WorldEval). Three make no
general claim. The sim-and-real recipe study, which supplies 22 of the 36
policy-level coefficients, uses them to compare simulators and post-training
recipes, and states that its results ``should not be interpreted as a
definitive ranking of existing simulators or policies''.

Our intervals measure how far a correlation over $n$ independent policies
speaks for policies beyond them. The uncertainty in ordering the tested
candidates, or in a paired contrast between two simulators on the same
policies, is a separate question. A few candidates evaluated with many trials
can be ordered precisely, and showing it needs trial-level or task-level data
that most papers do not print. The literature analysis
therefore shows that many published coefficients give limited evidence for
generalization to new policies, and that the reporting rarely quantifies
uncertainty in the selection decision itself. It does not show that the
tested candidates were ordered wrongly.

\begin{table}[htbp]
\caption{Published coefficients by class, and what the policy-level ones
support.}
\label{tab:b1counts}
\begin{center}
\small
\begin{tabular}{lrl}
\toprule
class & count & result \\
\midrule
policy-level, Fisher-$z$ interval & 25 & 15 contain zero; median width 1.06 of a possible 2 \\
policy-level, exact permutation test & 11 & 10 have $p>0.05$ \\
approximation (average or pooled) & 25 & shown, not counted \\
no policy-level interval here & 21 & --- \\
\midrule
total & 82 & 25 of 36 policy-level ones cannot rule out zero \\
\bottomrule
\end{tabular}
\end{center}
\end{table}

\textbf{Policy-level (36).} An ordinary correlation over $n\ge4$ independent
policies. We give a Fisher-$z$ interval at $n$, built
on the Fisher transform of the coefficient, which is roughly normal. For Spearman coefficients the
interval uses the Fieller--Hartley--Pearson variance $1.06/(n-3)$ (\citealp{fhp}). Where the
source prints full rankings, we give a two-sided exact permutation $p$-value over all orderings instead.
\textbf{Approximation (25).} A coefficient that is not a correlation over
policies: an average of several per-task correlations (11), or a correlation
pooled over task--policy cells that share policies (14). An interval computed
at the number of policies is shown in Figure~\ref{fig:fisherz} as a
sensitivity approximation but not counted, because the coefficient's target is
not the policy ranking. WorldGym is an example. Its 51 printed pairs reproduce
$r=0.785$, and a bootstrap over its 17 tasks gives $[+0.681,+0.870]$, an
interval about task--policy cells. As evidence about new policies, it rests on
three policies, and judging the order of those three would need their per-trial outcomes.
\textbf{No policy-level interval under this protocol (21).} The sample size is never stated (8), there are fewer than four
policies (9), or the unit is not a policy (4).

\begin{table}[htbp]
\caption{What each paper uses its evaluator--reality correlations for, from
the papers' own statements.}
\label{tab:claims}
\begin{center}
\footnotesize
\begin{tabular}{lll}
\toprule
paper & what the correlation is used to show & \stk{general claim about}{ranking policies} \\
\midrule
WorldEval & the order of four policies; a proxy for real evaluation & in wording only \\
WorldGym & agreement across 17 tasks with three policies & in wording only \\
PolaRiS & policy ranking in unseen environments & in wording only \\
SC3-Eval & checkpoint ranking, including one held-out task & stated as a goal \\
RoboWorld & policy ranking in general & yes \\
dWorldEval & ranking across architectures and checkpoints & in wording only \\
PiL-World & relative performance of one policy's checkpoints & no \\
GigaWorld-1 & agreement of a VLM judge with human raters & no \\
sim-and-real recipe & comparing simulators and post-training recipes & no, disclaimed \\
\bottomrule
\end{tabular}
\end{center}
\end{table}

At the level of papers, four of the nine (the sim-and-real recipe study,
WorldEval, RoboWorld, and PolaRiS) report at least one policy-level
coefficient whose interval excludes zero or whose permutation test gives
$p\le0.05$. Several coefficients come from the same study, so the counts above
are not independent failures. The count depends on the test direction. With
one-sided tests at 0.05 (a 90\% interval, or half the two-sided permutation
$p$), 20 of the 36 cannot rule out zero.

\paragraph{Without the dominant study, and per paper.} The
sim-and-real recipe study supplies 34 of the 82 coefficients, among them 22
of the 36 policy-level ones (20 of which cannot rule out zero). Without it,
14 policy-level coefficients remain, and 5 of their intervals contain zero
(WorldEval 5 of 6, RoboWorld 0 of 7, PolaRiS 0 of 1). Their median interval
width is 0.648 of a possible 2. Counting each paper once gives a third view
(Table~\ref{tab:perpaper}). Five of the nine papers (GigaWorld-1, PiL-World,
SC3-Eval, WorldGym, and dWorldEval) print no coefficient across four or more
independent policies, so no interval about new policies can be formed for
them. Two papers (RoboWorld and PolaRiS) have every policy-level coefficient
excluding zero, and two (WorldEval and the sim-and-real recipe study) are
mixed. The count of 25 of 36 therefore depends on one study, and the claim
that survives every view concerns reporting. Few published validations
quantify the uncertainty of the selection decision, and several cannot
support an interval about new policies.

\begin{table}[htbp]
\caption{Published coefficients per paper. A policy-level coefficient
cannot rule out zero when its 95\% interval contains zero or its two-sided
exact permutation test has $p>0.05$.}
\label{tab:perpaper}
\begin{center}
\footnotesize
\setlength{\tabcolsep}{3pt}
\begin{tabular}{lrrrrr}
\toprule
paper & coefficients & policy-level & \stk{cannot rule}{out zero} & approximation & \stk{no policy-level}{interval} \\
\midrule
sim-and-real recipe & 34 & 22 & 20 & 8 & 4 \\
SC3-Eval & 21 & 0 & 0 & 13 & 8 \\
WorldEval & 11 & 6 & 5 & 2 & 3 \\
RoboWorld & 7 & 7 & 0 & 0 & 0 \\
dWorldEval & 4 & 0 & 0 & 0 & 4 \\
PolaRiS & 2 & 1 & 0 & 1 & 0 \\
WorldGym & 1 & 0 & 0 & 1 & 0 \\
PiL-World & 1 & 0 & 0 & 0 & 1 \\
GigaWorld-1 & 1 & 0 & 0 & 0 & 1 \\
\midrule
all nine & 82 & 36 & 25 & 25 & 21 \\
without sim-and-real recipe & 48 & 14 & 5 & 17 & 17 \\
\bottomrule
\end{tabular}
\end{center}
\end{table}

\paragraph{Interval coverage at small $n$.} We checked coverage by
simulation (bivariate normal, 20{,}000 replicates per cell, $n=4$ to 8, true
correlation $\rho\in\{0,0.5,0.8,0.9,0.95\}$). The Pearson Fisher-$z$ interval covers
94.8--96.6\% of the time in every cell, slightly conservative at $n=4$. The
Spearman interval is unreliable at $n\le5$, mostly because a sample often
reaches a Spearman coefficient $|r_s|=1$, which has no interval. For this reason, the policy-level
Spearman coefficients at $n=5$ carry exact permutation tests instead. The
three Spearman intervals we do use are at $n=8$, where coverage is
94.6--95.3\% for $\rho\le0.9$. These coverage results apply to bivariate-normal
data.

\paragraph{Recomputed from published data.} All eleven Spearman coefficients of
the sim-and-real recipe study \citep{simrealrecipe} reproduce exactly from its
printed rankings. WorldEval's summary value 0.942 is the mean of three per-task
correlations over the same four policies, with intervals $[-0.039, +0.999]$,
$[-0.502, +0.998]$, and $[+0.325, +1.000]$. SC3-Eval's 0.929 is computed over
21 points that are three criteria on seven checkpoints. At the seven
independent checkpoints, its interval is $[+0.586, +0.990]$ rather than
$[+0.830, +0.971]$.

\paragraph{Resolution at $n=7$.} We simulated evaluator scores with true
correlation $r^\ast=0.929$ against the reference strengths. For each $n$ from
4 to 15 (10{,}000 iterations), we draw $n$ of the 15 RoboArena policies weighted by
episode count, take one bootstrap draw of their strengths, and generate scores
through a Gaussian copula (correlated normal draws) on van der Waerden normal
scores (ranks mapped to normal quantiles). At $n=7$ the
central 95\% of measured Pearson $r$ spans $[0.51, 0.96]$ on raw strengths and
$[0.86, 0.99]$ on normalized scores. The raw scale is wider because the
last-placed policy is an outlier. Here 0.929 is the copula correlation of the
simulated scores with the normal scores of the strengths. The simulation runs
forward, from a true correlation to the spread of measured ones. It illustrates
sampling variability at $n=7$ and is not a confidence set for the true
correlation behind an observed 0.929, which the intervals of
Table~\ref{tab:b1counts} provide. The same pattern holds
for the newest claim we found. RoboLab \citep{robolab} reports Spearman
$\rho=1.00$ and Pearson $r=0.68$ against RoboArena on four shared policies.
A perfect ordering of four policies has exact one-sided permutation
$p=1/24\approx0.042$ (two-sided $1/12$). This is limited evidence whose strength depends
on the test direction, and the Pearson interval is $[-0.81,+0.99]$.

\section{SIMPLER retrospective}
\label{app:simpler}

This section applies the decision-level audit to the aggregate success
rates that SIMPLER \citep{simpler} publishes. It is a retrospective on
published numbers. We ran no simulator, collected no robot data, and make no
matched comparison with the eight video evaluators. SIMPLER's code releases
the real and simulated (visual matching) success rate of each policy on five
Google Robot tasks with six policies each and four WidowX tasks with three
policies each. For each task, the \emph{real best} is the policy with the
highest real success rate, and the \emph{simulator's pick} is the policy with
the highest simulated success rate. Regret is the real success rate of the
real best minus that of the pick, in percentage points. For sensitivity
intervals under a beta-binomial model of the real trials, we draw each
policy's true real success rate from the Jeffreys posterior
$\mathrm{Beta}(k+\tfrac12, n-k+\tfrac12)$ for $k$ successes in $n$ trials
(10{,}000 draws, pick fixed). We report two measures with their means and
95\% intervals. With $\tilde p_j$ the drawn rate of policy $j$, $s$ the
simulator's pick, and $b$ the observed real best, M1 $=\max_j\tilde p_j-\tilde p_s$
is the regret to the true best of each draw. It leans upward because it
takes a maximum over noisy rates. M2 $=\tilde p_b-\tilde p_s$ is the gap
between the observed real best and the pick. We also report the share of draws in which
the pick is the true best. The intervals leave out the simulator's own
sampling noise, and a cost counts as established only when both intervals
exclude zero, a rule fixed before this analysis. The real trial counts come
from SIMPLER's appendix. It states them for six tasks, gives 54 trials
for open and close drawer together, and gives the same setup for carrot on plate as
for spoon on towel. RT-1 (Begin) ran 2 real trials on each drawer task, after
which its real evaluation was stopped (SIMPLER, Table IV). Every released real rate is a whole number of successes out
of the stated count, except one eggplant rate that does not change that
task's pick. MMRV and Pearson $r$ are recomputed from the same numbers and
reproduce SIMPLER's reported values to rounding. Pick coke can gives MMRV
0.031, move near 0.111, and SIMPLER's drawer entry (0.027) is the mean of the
open and close drawer group (0.055) and the apple task (0.000), which we
recompute as 0.028. For close drawer, SIMPLER prints $r=0.768$, the
three-decimal rates give 0.771, and without RT-1 (Begin) $r$ is 0.723.

\begin{table}[htbp]
\caption{SIMPLER's simulator pick and its real cost, per task, from
SIMPLER's released success rates. Regret in real success-rate points. M1 and
M2 are means with 95\% sensitivity intervals under a beta-binomial model of
the real trials. RT-1 conv.\ is RT-1 converged.
$^{\ast}$RT-1 (Begin) ran 2 real trials on the drawer tasks. $^{\dagger}$0.723
without RT-1 (Begin).}
\label{tab:simpler}
\begin{center}
\scriptsize
\setlength{\tabcolsep}{1.6pt}
\begin{tabular}{lllcrccrrrr}
\toprule
task & real best & simulator's pick & \stk{pick's}{real rank} & \stk{observed}{regret} & \stk{M1, regret to}{true best} & \stk{M2, gap to}{observed best} & \stk{P(pick is}{true best)} & MMRV & \stk{Pearson}{$r$} & \stk{real}{trials} \\
\midrule
pick coke can & RT-1 15\% & RT-1 conv. & 3 & 6.7 & 7.8 [0.0, 17.5] & 6.5 [$-$3.7, 16.9] & 0.04 & 0.031 & 0.975 & 75 \\
move near & RT-2-X & RT-2-X & 1 & 0.0 & 0.6 [0.0, 7.3] & 0 & 0.85 & 0.111 & 0.856 & 60 \\
open drawer & RT-1 conv. & RT-1 conv. & 1 & 0.0 & 1.1 [0.0, 11.7] & 0 & 0.82 & 0.000 & 0.983 & 27$^{\ast}$ \\
close drawer & RT-1 conv. & RT-1-X & 3 & 18.5 & 19.5 [2.4, 38.0] & 17.8 [$-$1.0, 37.2] & 0.01 & 0.123 & 0.771$^{\dagger}$ & 27$^{\ast}$ \\
apple in drawer & RT-1-X & RT-1-X & 1 & 0.0 & 0.3 [0.0, 5.2] & 0 & 0.94 & 0.000 & 0.969 & 27 \\
spoon on towel & Octo small & Octo small & 1 & 0.0 & 2.3 [0.0, 18.1] & 0 & 0.72 & 0.000 & 0.827 & 24 \\
carrot on plate & Octo base & Octo small & 2 & 16.7 & 16.2 [0.0, 36.4] & 15.9 [$-$3.9, 36.4] & 0.06 & 0.111 & 0.571 & 24 \\
stack cube & Octo small & Octo small & 1 & 0.0 & 0.2 [0.0, 2.5] & 0 & 0.95 & 0.000 & 1.000 & 24 \\
eggplant & Octo small & Octo small & 1 & 0.0 & 0.7 [0.0, 9.8] & 0 & 0.89 & 0.000 & 0.989 & 24 \\
\midrule
Google, mean of 5 & RT-1 conv. & RT-1 conv. & 1 & 0.0 & --- & --- & --- & 0.000 & 0.974 & sum \\
WidowX, mean of 4 & Octo small & Octo small & 1 & 0.0 & --- & --- & --- & 0.000 & 0.950 & sum \\
\bottomrule
\end{tabular}
\end{center}
\end{table}

Table~\ref{tab:simpler} gives three readings. First, regret and MMRV
answer different questions. On move near, MMRV is 0.111 but the pick is the
real best, so the regret is 0, because the misordered pair does not include
the top policy. On close drawer, MMRV is 0.123 and the pick costs 18.5
points, because the misorder is at the top. A deployer pays only for the second
error. Second, a positive correlation can sit on a costly pick. On close
drawer, at $r=0.771$ (0.723 without RT-1 Begin), the simulator picks the real
third at an observed cost of 18.5 points, and the pick is the true best in
0.01 of draws. With 27 real trials per policy, the M2 interval
$[-1.0, 37.2]$ contains zero, so this case is exploratory. On pick coke can,
at $r=0.975$, the observed cost is 6.7 points, with M2 $[-3.7, 16.9]$. No
SIMPLER cost meets the rule for an established cost, and 6 of the 9 picks are
the observed real best. Third, pooling hides the misses. Pooled over the five
Google Robot tasks, or over the four WidowX tasks, the simulator picks the
real best, while per task it misses on 3 of 9. The audit thus complements
MMRV by naming the pick and its cost.

\section{Proprietary API judge}
\label{app:apijudge}

We audited one proprietary API judge, Claude Opus 5.5, with the protocol of
the open-weight judges. It received the same inputs as InternVL3-8B on all
5{,}106 episodes. The frames, the frame indices, and the prompt match for
every episode, checked by hash. We set its effort to low. The API rejects a
temperature setting, and adaptive thinking cannot be turned off on this
model, so the client cannot control its sampling. The API returned the model
id \texttt{claude-opus-5-5} for every request. The judge scored 5{,}104 of the 5{,}106
episodes. Its two other replies put the score inside tags that the fixed
answer pattern does not read, so they stay unscored, and the matched cohort
loses two sessions (2{,}496 sessions). We measured its noise floor on an axis
different from the open-weight floors. Sending the identical request again
for 64 episodes changes 6 scores, three from 1 to 2 and one each from 3 to 4,
4 to 1, and 3 to 1.

Table~\ref{tab:apijudge} gives its report card on the matched cohort. On all
sessions it picks $\pi_0$-FAST, the reference winner, with a frozen-choice
regret of 0.002 $[0.000, 0.036]$. The pick is the reference winner in 0.941 of
draws. Its $\tau$ is $+0.905$ $[+0.524, +1.000]$, with an exact one-sided
permutation $p$ of 0.0014. Its tie rate is 0.530, and its pairwise accuracy is
0.712 $[0.701, 0.724]$ against 0.572 for always calling a tie. Under the
mean-score decision rule it also picks $\pi_0$-FAST.

\begin{table}[htbp]
\caption{Report card of Claude Opus 5.5, matched cohort. Regret in reference
log-strength, mean and 95\% interval over 10{,}000 draws.}
\label{tab:apijudge}
\begin{center}
\footnotesize
\setlength{\tabcolsep}{3pt}
\begin{tabular}{lrcccc}
\toprule
target & sessions & $\tau$ [95\% CI] & \stk{winner}{agreement} & regret [95\% CI] & \stk{share with}{regret $\le0.2$} \\
\midrule
session & 2{,}496 & $+0.905$ $[+0.524, +1.000]$ & 0.934 & 0.003 $[0.000, 0.045]$ & 0.999 \\
rater & 2{,}496 & $+0.905$ $[+0.238, +1.000]$ & 0.751 & 0.036 $[0.000, 0.276]$ & 0.934 \\
site & 2{,}496 & $+0.905$ $[+0.143, +1.000]$ & 0.747 & 0.034 $[0.000, 0.274]$ & 0.945 \\
sites equal & 2{,}496 & $+0.714$ $[+0.143, +0.905]$ & 0.381 & 0.125 $[0.000, 0.524]$ & 0.737 \\
raters equal & 2{,}496 & $+0.238$ $[-0.238, +0.714]$ & 0.124 & 0.352 $[0.000, 1.012]$ & 0.327 \\
w/o dominant & 1{,}151 & $+0.810$ $[+0.143, +0.905]$ & 0.341 & 0.090 $[0.000, 0.325]$ & 0.845 \\
\bottomrule
\end{tabular}
\end{center}
\end{table}

\paragraph{Paired contrasts.} Table~\ref{tab:apipaired} compares
Claude Opus 5.5 with LLM-as-a-Verifier, Qwen2.5-VL-72B, and the human
progress score on the 2{,}496 sessions that every evaluator scored. It uses
the procedures of Appendix~\ref{app:full}, the double bootstrap (200 outer by
500 inner resamples) for winner agreement, paired draws for $\tau$, and
held-out regret among the six competitive policies (1{,}953 sessions, 977 in
the selection half). Every interval contains zero, so no difference between
these evaluators is established.

\begin{table}[htbp]
\caption{Paired contrasts of Claude Opus 5.5 with other evaluators, 2{,}496
sessions, 95\% intervals. A negative regret difference means Claude Opus 5.5's pick
gives up less.}
\label{tab:apipaired}
\begin{center}
\footnotesize
\begin{tabular}{llc}
\toprule
measure & contrast & difference [95\% CI] \\
\midrule
winner agreement & Claude Opus 5.5 $-$ LLM-as-a-Verifier & $+0.139$ $[-0.106, +0.525]$ \\
winner agreement & Claude Opus 5.5 $-$ Qwen2.5-VL-72B & $+0.290$ $[-0.070, +0.776]$ \\
$\tau$ & Claude Opus 5.5 $-$ LLM-as-a-Verifier & $+0.095$ $[-0.190, +0.381]$ \\
$\tau$ & Claude Opus 5.5 $-$ human progress score & $0.000$ $[-0.381, +0.190]$ \\
held-out regret, $m=200$ & Claude Opus 5.5 $-$ LLM-as-a-Verifier & $-0.032$ $[-0.119, +0.040]$ \\
held-out regret, $m=977$ & Claude Opus 5.5 $-$ LLM-as-a-Verifier & $-0.064$ $[-0.191, +0.058]$ \\
held-out regret, $m=200$ & Claude Opus 5.5 $-$ Qwen2.5-VL-72B & $-0.042$ $[-0.130, +0.020]$ \\
held-out regret, $m=977$ & Claude Opus 5.5 $-$ Qwen2.5-VL-72B & $-0.086$ $[-0.250, +0.033]$ \\
\bottomrule
\end{tabular}
\end{center}
\end{table}

\section{ArmnetBench}
\label{app:armnet}

\paragraph{Setup.} ArmnetBench v0.1 \citep{armnetbench} releases rollouts of
seven policies on low-cost robot arms. We keep its 2{,}518 benchmark rollouts
of $\pi_{0.5}$, $\pi_0$, GR00T N1.7, Diffusion, ACT, MolmoAct 2, and SmolVLA
on 12 tasks, about 30 per policy and task. The release does not mark which
rollouts form the benchmark, so a filter on the episode identifiers selects
them. It reproduces all 7 rows of the benchmark's Table 5, all 84 cells of its
Table 6, and its label totals (690 successful, 89 suboptimal, 1{,}739 failed).
The on-site operator labels each rollout. The reference is each policy's
pooled strict success (successful only), and a sensitivity reference also
counts suboptimal rollouts. The eight open-weight configurations run with
their frozen RoboArena settings on the top camera, which shows the full scene
for every policy, with the dataset's task string as the instruction. Initial
states are sampled independently per policy, so there are no paired sessions,
and each evaluator ranks the policies by mean score. Regret is the winner's
strict success minus the pick's, in percentage points. The bootstrap resamples
rollouts within each task and policy cell (10{,}000 draws). Frozen-choice
regret, as on RoboArena, fixes the evaluator's full-data pick and resamples
only the reference. Winner agreement and the reselected regret, which picks
again in each draw, are procedure diagnostics. A cost is established when its
frozen interval excludes zero under both the rollout bootstrap and the
session-inflated interval described below. AUROC is the chance that a
random successful rollout scores above a random failed one.
All rules were fixed before any score existed, with one change after the
first readout. The first rule judged a cost on the reselected interval. We
then adopted the frozen-choice interval, the cost measure of RoboArena, and
added the session-inflated interval. Under the first rule, only SigLIP2-B/16's
cost was established (reselected $[14.8, 27.1]$). The costs of RoboReward-4B
and Qwen2.5-VL-7B were not ($[0.0, 23.8]$ and $[0.0, 37.6]$).

\paragraph{Results.} $\pi_{0.5}$ is the reference winner, with 47.6\% strict
success, 12.5 points ahead of $\pi_0$. It is the sole winner in 9{,}998 of
10{,}000 draws, tied with $\pi_0$ in one, and behind it in one.
Table~\ref{tab:armnet} gives each evaluator's audit. Five evaluators pick
$\pi_{0.5}$ on the full data, and three of them keep it in more than 0.9 of
draws. The other three pick other policies at costs established under the
frozen-choice rule. SigLIP2-B/16 picks Diffusion at 21.0 $[15.1, 26.8]$ points,
Qwen2.5-VL-7B picks SmolVLA at 32.6 $[26.8, 38.2]$, and RoboReward-4B picks
$\pi_0$ at 12.5 $[6.1, 18.7]$, each established under the rollout bootstrap
and the session-inflated interval. The bootstrap $\tau$ intervals of SigLIP2-B/16
($[+0.048, +0.488]$) and RoboReward-4B ($[+0.238, +0.714]$) exclude zero, but
an exact permutation test does not (one-sided $p=0.191$ and $0.119$). The
same test gives $p=0.068$ for Qwen2.5-VL-72B, which picks the winner. The
$\tau$ interval of Qwen2.5-VL-7B ($[-0.048, +0.429]$) contains zero. All eight
evaluators parse at least 0.983 of the rollouts. Under the sensitivity
reference and without MolmoAct 2, every pick is unchanged, and under the
sensitivity reference every label is unchanged too. Under the sensitivity reference, ACT and MolmoAct 2 exchange fifth and sixth
place (69 and 68 strict successes of 360, and 76 and 78 when suboptimal
rollouts count). RoboReward-4B's $\tau$ becomes $+0.524$ $[+0.238, +0.810]$
and Qwen2.5-VL-72B's $+0.429$ $[+0.143, +0.714]$. Both picks are unchanged,
and RoboReward-4B's frozen cost is 11.1 $[5.0, 17.3]$ points
(session-inflated $[1.8, 20.5]$), still established. Without MolmoAct 2, both
have $\tau=+0.467$. Per task, the pick
is a task winner in 0 (SigLIP2-B/16) to 6 of the 11 tasks where some policy
succeeds. In a simulation on the real labels, a scorer with no information
picks the winner in 2\% of datasets, and one with AUROC near 0.76 in 70\%.

\begin{table}[!htb]
\caption{The audit on ArmnetBench, strict reference, 10{,}000 draws. Pick rank
is the reference rank of the pick. Frozen-choice regret in success-rate
points, with the rollout and the session-inflated 95\% intervals ($\phi$ upper
bound 1.92). The
clip-length scorer prefers shorter clips. LLM-as-a-Verif.\ is
LLM-as-a-Verifier. The label established marks a frozen cost whose rollout
and session-inflated intervals both exclude zero, a rule adopted after the
first readout (Setup paragraph).
WA
(winner agreement) and the reselected interval are diagnostics.}
\label{tab:armnet}
\begin{center}
\scriptsize
\setlength{\tabcolsep}{1.3pt}
\begin{tabular}{llcccl@{\hspace{6pt}}ccc}
\toprule
evaluator & \stk{pick}{(rank)} & \stk{frozen}{regret} & \stk{rollout}{95\%} & \stk{session-}{inflated} & label & $\tau$ [95\% CI] & AUROC & \stk{diagnostics:}{WA, reselected} \\
\midrule
LLM-as-a-Verif. & $\pi_{0.5}$ (1) & 0.0 & $[0.0, 0.0]$ & $[0.0, 0.0]$ & winner & \stk{$+0.714$}{$[+0.619, +1.000]$} & 0.823 & \stk{0.987}{$[0.0, 0.0]$} \\
Qwen2.5-VL-72B & $\pi_{0.5}$ (1) & 0.0 & $[0.0, 0.0]$ & $[0.0, 0.0]$ & winner & \stk{$+0.524$}{$[+0.143, +0.683]$} & 0.573 & \stk{0.933}{$[0.0, 14.8]$} \\
Cosmos-Reason2-8B & $\pi_{0.5}$ (1) & 0.0 & $[0.0, 0.0]$ & $[0.0, 0.0]$ & winner & \stk{$+0.905$}{$[+0.524, +1.000]$} & 0.652 & \stk{0.914}{$[0.0, 16.8]$} \\
RoboReward-8B & $\pi_{0.5}$ (1) & 0.0 & $[0.0, 0.0]$ & $[0.0, 0.0]$ & winner & \stk{$+0.683$}{$[+0.390, +0.905]$} & 0.627 & \stk{0.725}{$[0.0, 15.9]$} \\
InternVL3-8B & $\pi_{0.5}$ (1) & 0.0 & $[0.0, 0.0]$ & $[0.0, 0.0]$ & winner & \stk{$+0.619$}{$[+0.333, +0.810]$} & 0.615 & \stk{0.699}{$[0.0, 19.6]$} \\
RoboReward-4B & $\pi_0$ (2) & 12.5 & $[6.1, 18.7]$ & $[3.7, 21.0]$ & established & \stk{$+0.429$}{$[+0.238, +0.714]$} & 0.667 & \stk{0.171}{$[0.0, 23.8]$} \\
Qwen2.5-VL-7B & SmolVLA (7) & 32.6 & $[26.8, 38.2]$ & $[24.9, 40.3]$ & established & \stk{$+0.143$}{$[-0.048, +0.429]$} & 0.453 & \stk{0.034}{$[0.0, 37.6]$} \\
SigLIP2-B/16 & Diffusion (4) & 21.0 & $[15.1, 26.8]$ & $[12.9, 29.1]$ & established & \stk{$+0.333$}{$[+0.048, +0.488]$} & 0.522 & \stk{0.005}{$[14.8, 27.1]$} \\
\midrule
clip length & GR00T N1.7 (3) & 18.2 & $[12.1, 24.3]$ & $[9.7, 26.7]$ & established & \stk{$+0.333$}{$[+0.143, +0.524]$} & 0.879 & \stk{0.000}{$[12.1, 24.3]$} \\
\bottomrule
\end{tabular}
\end{center}
\end{table}

\paragraph{Controls.} Successful rollouts are trimmed at completion, so clip
length carries label information. A scorer that prefers shorter clips
separates success from failure with AUROC 0.879, above every evaluator (0.453
to 0.823), yet it picks GR00T N1.7 at a cost of 18.2 $[12.1, 24.3]$ points.
Per-rollout success detection does not show the pick either. RoboReward-4B
has a higher AUROC (0.667) than four of the five evaluators that pick the
winner (0.573 to 0.652).
We adjust each score for clip length within its task, as the residual
of a within-task linear fit on log clip length. After this adjustment, LLM-as-a-Verifier,
Qwen2.5-VL-72B, and Cosmos-Reason2-8B keep $\pi_{0.5}$ (winner agreement 0.708, 0.737,
and 0.544), RoboReward-8B and InternVL3-8B move to $\pi_0$, and RoboReward-4B
moves to Diffusion. Within each
task and label, the mean correlation between score and clip length lies
between $-0.062$ and $+0.178$ for every evaluator. As on RoboArena, InternVL3-8B
keeps its pick with shuffled frames (winner agreement 0.902), and with the
first frame alone it picks MolmoAct 2 at a frozen cost of 28.7 $[22.9, 34.3]$
points. SigLIP2-B/16's shuffled and first-frame inputs give the same pick and the
same frozen interval as its video input.

\paragraph{Recording sessions.} Rollouts in one recording session share
conditions. 81 of the 84 task and policy cells come from one recording block,
so a block bootstrap is degenerate, and we use a variance inflation instead.
In the 27 informative cells recorded in two or three sessions, the session
overdispersion of the strict labels is $\hat\phi=1.18$ (upper 95\% bound
1.92, $P=0.227$ for overdispersion), so session-to-session variation is within
binomial noise. The session-inflated intervals widen the rollout intervals by
the square root of the upper bound, which assumes that a new recording day
varies about as much as a new session within a day.

\paragraph{Filter choices.} In a task and policy pair with more than 30
rollouts, the filter treats the earlier-dated recording session as the extra
run, keeps MolmoAct 2's sessions of 8 July 2026, and resolves two SmolVLA
cells by episode and session. In four cells the candidate sessions have
identical labels, so the choice cannot move the reference. Dropping the 120
rollouts kept in those cells changes one pick. SigLIP2-B/16 moves from Diffusion
to ACT, still at an established cost of 24.6 $[18.7, 30.5]$ points. Dropping
the three tasks that hold those cells changes the benchmark itself and three
picks, among them InternVL3-8B, which moves from $\pi_{0.5}$ to $\pi_0$ at a
cost of 16.1 $[8.7, 23.5]$.

\paragraph{Limits.} The on-site operator labels each rollout, and no blind
rater judged the rollouts. The video is 240p at 20 frames per second from one camera. The
evaluators that read video natively have no frame control, and the API judge
of Appendix~\ref{app:apijudge} was not run on this benchmark.

\paragraph{Orderings at each value of $\tau$.} With seven policies and no ties,
we count all 5{,}040 orderings by their $\tau$ against the true order
(Table~\ref{tab:taucount}). Each ordering counts once, so the table is a fact
about $\tau$ alone. It does not say how often a real evaluator picks the best
policy. At $\tau=+0.714$, 29 of the 49 orderings put the best policy first,
and the top-ranked policy can be as low as fourth. The share of orderings at
or above a value is the one-sided exact permutation $p$ of the Results paragraph.

\begin{table}[htbp]
\caption{All 5{,}040 orderings of seven policies, grouped by their $\tau$
against the true order. Lowest rank is the worst true rank that the
top-ranked policy can have at that $\tau$. The last column counts the
orderings with at least that $\tau$, and its share of 5{,}040 is the one-sided
exact permutation $p$.}
\label{tab:taucount}
\begin{center}
\footnotesize
\begin{tabular}{rrrrr}
\toprule
$\tau$ & orderings & best policy first & lowest rank & at or above ($p$) \\
\midrule
$+0.905$ & 6 & 5 (83\%) & 2 & 7 (0.001) \\
$+0.810$ & 20 & 14 (70\%) & 3 & 27 (0.005) \\
$+0.714$ & 49 & 29 (59\%) & 4 & 76 (0.015) \\
$+0.619$ & 98 & 49 (50\%) & 5 & 174 (0.035) \\
$+0.524$ & 169 & 71 (42\%) & 6 & 343 (0.068) \\
$+0.429$ & 259 & 90 (35\%) & 7 & 602 (0.119) \\
$+0.333$ & 359 & 101 (28\%) & 7 & 961 (0.191) \\
\bottomrule
\end{tabular}
\end{center}
\end{table}

\section{Registration: hypotheses and outcomes}
\label{app:prereg}
\label{app:dev}
\label{app:b3}

We registered six hypotheses, the policy set, the aggregation, the
contamination and compliance rules, and the software environment before the
full campaign. Small pilot runs on 64 episodes preceded the registration and
informed its engineering choices (camera priority, frame caps, checkpoint
conversion). They did not inform its hypotheses. Table~\ref{tab:hyp} gives each outcome. One
hypothesis resolved as predicted, one was falsified, one is inconclusive, one
could not be measured on this data, and two were not run.

\begin{table}[!htb]
\caption{Registered hypotheses and outcomes.}
\label{tab:hyp}
\begin{center}
\small
\begin{tabular}{l>{\raggedright\arraybackslash}p{0.34\textwidth}>{\raggedright\arraybackslash}p{0.46\textwidth}}
\toprule
& prediction & outcome \\
\midrule
H1 & evaluators name different winners & \textbf{confirmed}: the six evaluators name three different winners, and four of six name a winner other than the reference's. \\
H2 & a no-pixel evaluator retains $\geq$ half the video $\tau$ & \textbf{not measurable}: both sides of a session share one instruction, so blind prompts are identical. \\
H3 & the $n{=}7$ interval for Pearson $r$ contains 0.5 & \textbf{falsified}, narrowly: the raw-scale band starts at 0.51. \\
H4 & some evaluator scores injected bad episodes above the median & \textbf{not run}. \\
H5 & benchmark MAE order disagrees with ranking order & \textbf{inconclusive}: MAE varies $1.8\times$ across three judges whose $\tau$ cannot be separated. \\
H6 & downstream correlations of world-model judges span $\geq 0.4$ & \textbf{not run}: it needs regenerated videos. \\
\bottomrule
\end{tabular}
\end{center}
\end{table}

\begin{table}[!htb]
\caption{Status of each result. \emph{Registered}: fixed before we scored all
episodes. \emph{Amended}: changed before we examined their outcome.
\emph{Exploratory}: added after we saw results. The second-camera and
API-judge audits (Appendices~\ref{app:camera2} and~\ref{app:apijudge}) follow
rules fixed before their scores existed, as does ArmnetBench
(Appendix~\ref{app:armnet}) except its cost rule. SIMPLER
(Appendix~\ref{app:simpler}) uses published results.}
\label{tab:claimstatus}
\begin{center}
\footnotesize
\begin{tabular}{>{\raggedright\arraybackslash}p{0.29\linewidth}>{\raggedright\arraybackslash}p{0.20\linewidth}>{\raggedright\arraybackslash}p{0.41\linewidth}}
\toprule
registered & amended & exploratory \\
\midrule
reference and policy set; induced-preference aggregation; $\tau$ with session
bootstrap; registered hypotheses H1, H3 and H5 of six (Appendix~\ref{app:prereg}); contamination control
& parse rule for tag-declaring judges; confound runs; noise floors on every judge
& winner agreement and regret (with intervals); rater, site, and dominant-contributor targets;
expected-value readout; mean-score aggregation; inclusion thresholds; 72B and
LLM-as-a-Verifier; human progress score; stacked re-scoring (a learned combination of evaluators); measured reruns;
corrected literature table; literature without the dominant study \\
\bottomrule
\end{tabular}
\end{center}
\end{table}

\paragraph{Changes after registration.} Three changes were made after
registration and before the affected outcomes were examined: the parse rule
for tag-declaring evaluators (Appendix~\ref{app:setup}), the activation of the
confound runs, and the extension of the noise floor to every evaluator after
InternVL3-8B's kernel sensitivity appeared. Every decision-level analysis in the main text (winner agreement, regret,
population targets, readout and aggregation controls, inclusion thresholds,
the two added configurations) was added after registration and is exploratory
(Table~\ref{tab:claimstatus}). The registered analysis named a Holm correction
(a step-down adjustment for multiple tests) without $p$-values or an ordering, so it could not be executed as written.
Testing each registered evaluator's $\tau$ against zero with bootstrap
$p$-values and a Holm adjustment rejects zero for all six at $\alpha=0.05$
(adjusted $p$ from 0.0024 to 0.0032). H5 was registered over the judges on
RoboRewardBench and run over the three we audit.

\paragraph{Claims excluded by the registration.} The registration excludes
claims about evaluators or policies we did not test, claims about running an
evaluator in a closed control loop, causal claims beyond what the confound
runs show, and rankings of the audited evaluators against one another on
$\tau$. The paper follows these limits.

\section{Extended related work}
\label{app:related_ext}

\paragraph{Automatic evaluators for robot policies.}
World models generate an episode, and human raters or a model judge success on
the generated rollout
\citep{worldeval,worldgym,ctrlworld,sc3eval,roboworld,dworldeval,pilworld,gigaworld}.
Reward models score a real episode directly. For instance, RoboReward \citep{roboreward}
releases 4B and 8B checkpoints and the RoboRewardBench leaderboard, scored by
mean absolute error against human-verified progress labels. Concurrent work
\citep{trustroboreward} critiques its 1--5 scores. LLM-as-a-Verifier
\citep{llmv2026} reads a continuous score from token probabilities and reports
87.4\% pairwise accuracy on RoboRewardBench with Qwen3.6-35B. General LLMs, and
VLMs in the same way, are prompted as judges \citep{mtbench}, and vision-language similarity serves
as a zero-shot reward \citep{vlmrm,roboclip}. R2S-Eval \citep{r2seval},
concurrent with this work, has eight open-weight VLMs compare rollout pairs in
calibrated simulation and aggregates the preferences with Bradley--Terry over
six policies, the aggregation we audit. Simulation suites validate the same
way. For instance, RoboLab \citep{robolab} checks itself against RoboArena on four shared
policies. From the values printed and plotted in the PolaRiS
\citep{polaris} and RoboLab papers, both simulators rank $\pi_{0.5}$ first
among the four policies they share with RoboArena. Our human reference
restricted to those four does too, so the regret of their pick is zero. The
simulators run joint-position versions of these policies, while RoboArena and
our audit score the joint-velocity checkpoints. Most of these systems validate by correlating their scores with real
outcomes over three to eight policies or checkpoints.

\paragraph{Human ground truth for robot policies.}
RoboArena \citep{roboarena} runs distributed double-blind A/B evaluation on
DROID hardware and releases the raw comparisons. AutoEval \citep{autoeval}
automates real-robot evaluation with success detection and scene resets on
WidowX arms. \citet{badbehavior} test three reward models on RoboArena
labels and find preference-ordering accuracy falling from 0.72--0.77 on
pick-and-place to 0.52--0.62 on tool use. They do not study policy selection.
ArmnetBench \citep{armnetbench} adds 2{,}518 human-scored rollouts
(Appendix~\ref{app:armnet}).

\paragraph{Auditing evaluators elsewhere.}
LLM judges disagree with humans, prefer their own generations
\citep{selfpreference}, are sensitive to candidate order
\citep{mtbench,positionbias}, and face a proven ceiling as substitutes for
human labels \citep{judgelimits}. Tool-use audits find substantial
evaluator--human disagreement \citep{toolaudit}. Methodology papers urge
authors to report variance, standard errors, and sample size
\citep{showyourwork,mlvariance,evalerrorbars}. Numerical nondeterminism in
LLM inference is documented for text generation
\citep{llmnondeterminism,defeatingnondeterminism}. Embodied evaluators add
video decoding, frame sampling, and camera choice, which can change the visual
evidence an evaluator sees. Our implementation controls hold decoded pixels
and all other inputs fixed.

\section{Second camera}
\label{app:camera2}

\paragraph{Design.} Each RoboArena episode records two exterior cameras and
a wrist camera. The main audit gives every evaluator one exterior camera, the
right one when its video exists and otherwise the left. We re-scored the
eight open-weight configurations under three other views. V1 is the other
exterior camera, scored on the 1{,}826 episodes that have both exterior
cameras. V2 is the wrist camera on all 5{,}106 episodes. V3 is the
per-episode mean of the scores from the original view, V2, and V1 where it
exists. The re-scoring ran on other GPUs than the main audit, so each view is
compared with V0r, the original view re-scored on the same type of card with
the same frozen configuration. V1 is read on the 884 sessions in which both
episodes have both exterior cameras. V2 and V3 are read on the matched cohort
(2{,}498 sessions, 2{,}490 for Cosmos-Reason2-8B and 2{,}430 for LLM-as-a-Verifier after
unparsed episodes). Every difference is paired over the same 10{,}000 session
draws. \emph{Session agreement} is the mean per-session credit
$1-|w_{\mathrm{human}}-w_{\mathrm{evaluator}}|$, with $w$ equal to 1 when
episode A wins, 0.5 for a tie, and 0 when B wins. The analysis rules were
fixed before any view was scored.

\begin{table}[htbp]
\caption{The audit under other camera views. $\Delta\tau$ is the view's $\tau$
minus that of V0r, with its paired 95\% interval. Pick rank and frozen regret
(reference log-strength) are given for V0r $\to$ the view, against the
reference fitted on the same cohort. $\Delta$ regret is the paired change in
frozen regret when the pick changes (--- when it does not). $\Delta$ agreement is the change in
session agreement. V1 rows use the 884 sessions with both exterior cameras,
and V2 and V3 rows the matched cohort.}
\label{tab:camera2}
\begin{center}
\scriptsize
\setlength{\tabcolsep}{2.2pt}
\begin{tabular}{llccccc}
\toprule
evaluator & view & $\Delta\tau$ [95\% CI] & pick rank & frozen regret & \stk{$\Delta$ regret}{95\% CI} & $\Delta$ agreement [95\% CI] \\
\midrule
RoboReward-4B & V1 & $+0.000$ $[-0.571, +0.286]$ & 2 $\to$ 2 & 0.117 $\to$ 0.117 & --- & $+0.001$ $[-0.023, +0.024]$ \\
 & V2 & $+0.095$ $[-0.286, +0.476]$ & 1 $\to$ 1 & 0.002 $\to$ 0.002 & --- & $-0.007$ $[-0.022, +0.008]$ \\
 & V3 & $+0.000$ $[-0.190, +0.381]$ & 1 $\to$ 1 & 0.002 $\to$ 0.002 & --- & $+0.028$ $[+0.017, +0.038]$ \\
\addlinespace[1pt]
RoboReward-8B & V1 & $+0.286$ $[-0.286, +0.667]$ & 2 $\to$ 1 & 0.117 $\to$ 0.039 & \stk{$-0.078$}{$[-0.373, +0.220]$} & $+0.008$ $[-0.014, +0.030]$ \\
 & V2 & $-0.095$ $[-0.381, +0.381]$ & 1 $\to$ 1 & 0.002 $\to$ 0.002 & --- & $-0.007$ $[-0.021, +0.006]$ \\
 & V3 & $-0.095$ $[-0.190, +0.381]$ & 1 $\to$ 1 & 0.002 $\to$ 0.002 & --- & $+0.029$ $[+0.019, +0.038]$ \\
\addlinespace[1pt]
Cosmos-Reason2-8B & V1 & $+0.381$ $[-0.190, +0.857]$ & 2 $\to$ 1 & 0.119 $\to$ 0.039 & \stk{$-0.079$}{$[-0.381, +0.229]$} & $+0.032$ $[+0.003, +0.061]$ \\
 & V2 & $+0.000$ $[-0.286, +0.476]$ & 2 $\to$ 4 & 0.183 $\to$ 0.224 & \stk{$+0.041$}{$[-0.141, +0.226]$} & $+0.025$ $[+0.007, +0.043]$ \\
 & V3 & $+0.095$ $[-0.190, +0.476]$ & 2 $\to$ 2 & 0.183 $\to$ 0.183 & --- & $+0.044$ $[+0.031, +0.057]$ \\
\addlinespace[1pt]
Qwen2.5-VL-7B & V1 & $-0.286$ $[-0.476, +0.381]$ & 3 $\to$ 3 & 0.171 $\to$ 0.171 & --- & $+0.011$ $[-0.015, +0.037]$ \\
 & V2 & $+0.000$ $[-0.476, +0.286]$ & 2 $\to$ 1 & 0.182 $\to$ 0.002 & \stk{$-0.180$}{$[-0.382, +0.013]$} & $-0.003$ $[-0.019, +0.013]$ \\
 & V3 & $+0.095$ $[-0.190, +0.286]$ & 2 $\to$ 1 & 0.182 $\to$ 0.002 & \stk{$-0.180$}{$[-0.382, +0.013]$} & $+0.019$ $[+0.008, +0.031]$ \\
\addlinespace[1pt]
InternVL3-8B & V1 & $+0.095$ $[-0.476, +0.381]$ & 1 $\to$ 2 & 0.039 $\to$ 0.117 & \stk{$+0.078$}{$[-0.220, +0.373]$} & $+0.002$ $[-0.020, +0.025]$ \\
 & V2 & $-0.381$ $[-0.571, +0.286]$ & 2 $\to$ 5 & 0.182 $\to$ 0.296 & \stk{$+0.114$}{$[-0.068, +0.300]$} & $+0.026$ $[+0.011, +0.042]$ \\
 & V3 & $-0.095$ $[-0.476, +0.286]$ & 2 $\to$ 4 & 0.182 $\to$ 0.231 & \stk{$+0.049$}{$[-0.132, +0.228]$} & $+0.050$ $[+0.038, +0.061]$ \\
\addlinespace[1pt]
SigLIP2-B/16 & V1 & $-0.762$ $[-0.857, +0.190]$ & 7 $\to$ 7 & 2.482 $\to$ 2.482 & --- & $+0.010$ $[-0.029, +0.050]$ \\
 & V2 & $+1.333$ $[+0.476, +1.524]$ & 7 $\to$ 2 & 3.125 $\to$ 0.182 & \stk{$-2.942$}{$[-3.315, -2.607]$} & $+0.153$ $[+0.127, +0.179]$ \\
 & V3 & $+1.238$ $[+0.286, +1.429]$ & 7 $\to$ 3 & 3.125 $\to$ 0.208 & \stk{$-2.916$}{$[-3.294, -2.585]$} & $+0.110$ $[+0.088, +0.132]$ \\
\addlinespace[1pt]
Qwen2.5-VL-72B & V1 & $+0.190$ $[-0.381, +0.571]$ & 3 $\to$ 3 & 0.171 $\to$ 0.171 & --- & $-0.001$ $[-0.024, +0.023]$ \\
 & V2 & $-0.190$ $[-0.571, +0.190]$ & 1 $\to$ 1 & 0.002 $\to$ 0.002 & --- & $-0.011$ $[-0.026, +0.005]$ \\
 & V3 & $+0.095$ $[-0.286, +0.190]$ & 1 $\to$ 1 & 0.002 $\to$ 0.002 & --- & $+0.036$ $[+0.025, +0.048]$ \\
\addlinespace[1pt]
LLM-as-a-Verifier & V1 & $+0.000$ $[-0.476, +0.476]$ & 1 $\to$ 3 & 0.046 $\to$ 0.194 & \stk{$+0.148$}{$[-0.164, +0.465]$} & $+0.001$ $[-0.030, +0.034]$ \\
 & V2 & $-0.095$ $[-0.476, +0.286]$ & 1 $\to$ 1 & 0.003 $\to$ 0.003 & --- & $+0.002$ $[-0.018, +0.021]$ \\
 & V3 & $-0.095$ $[-0.381, +0.286]$ & 1 $\to$ 1 & 0.003 $\to$ 0.003 & --- & $+0.023$ $[+0.007, +0.038]$ \\
\bottomrule
\end{tabular}
\end{center}
\end{table}

\paragraph{Results.} Table~\ref{tab:camera2} gives, for each view, the change
in $\tau$, the pick, its frozen-choice regret and the change in it, and the change in
session agreement. Several picks move. For every evaluator other than SigLIP2-B/16
whose pick moves, the $\Delta$ regret column gives a 95\% interval that contains
zero. SigLIP2-B/16's two moves cut its regret by 2.9 in log-strength (both intervals exclude zero),
and re-scoring the
original view on new hardware alone moved one pick (see the paragraph on
re-scoring below).
Under the wrist view, Qwen2.5-VL-7B's pick moves from the runner-up to the
reference winner, and the picks of InternVL3-8B and Cosmos-Reason2-8B move from rank 2 to
ranks 5 and 4. Under the other exterior camera, LLM-as-a-Verifier's pick moves
from rank 1 to rank 3 on the 884 sessions. The V1 pick changes of
RoboReward-8B, Cosmos-Reason2-8B, and InternVL3-8B are within what a 15\% loss of signal
also produces in simulation.
For the seven judges, no $\Delta\tau$ interval
excludes zero under any view, although the point estimates reach $\pm 0.381$,
and no view brings their $\tau$ closer to the human progress score's $+0.905$. With the wrist
camera, SigLIP2-B/16's $\tau$ rises from $-0.714$ to $+0.619$ ($\Delta\tau=+1.333$
$[+0.476, +1.524]$), its pick moves from the last policy to rank 2, and its
frozen-choice regret falls by 2.94 $[2.61, 3.32]$. The mean of the views (V3) raises
session agreement for all eight configurations, by $+0.019$ to $+0.050$ for
the seven judges and $+0.110$ for SigLIP2-B/16. Part of this gain comes from fewer
tied sessions, because a mean of discrete answers splits ties. RoboReward-4B's
tied sessions fall from 1{,}015 to 611, and Cosmos-Reason2-8B's from 1{,}033 to 482.

\paragraph{Re-scoring on new hardware.} Re-scoring alone matters. On the
matched cohort, re-scoring the original view on the new cards (V0r against the
stored scores) moved RoboReward-4B's pick from the runner-up, its pick in
Table~\ref{tab:headline}, to the reference winner, with a change in session
agreement of $-0.005$ $[-0.009, -0.001]$. Cosmos-Reason2-8B changed 1{,}209 of 5{,}095
episode scores (23.7\%), close to the 23.1\% floor of the torch-version change
in Section~\ref{sec:fragility}, and its agreement changed by $-0.014$
$[-0.026, -0.003]$. RoboReward-4B and -8B, Qwen2.5-VL-7B and -72B, and
InternVL3-8B changed 2.1\% to 6.6\% of their scores. SigLIP2-B/16 differs only in
floating point, and LLM-as-a-Verifier samples at temperature 1.0. No other
pick moved, and every $\Delta\tau$ interval of this hardware change contains
zero. This is why every view is compared with V0r on the same type of card.

\paragraph{Control band.} 12 of the 24 view tests of session agreement have an
interval that excludes zero, and 9 remain after Holm correction (a step-down
adjustment for multiple tests). In three stored reruns of the original view
(an attention-kernel change for InternVL3-8B and two reruns of
LLM-as-a-Verifier, each on both cohorts), 0 of 6 such tests fire. The view
effects on agreement are therefore real but small, and most of them come
from the mean of the views.

\section{Released artifacts}
\label{app:artifacts}

The code repository \url{https://github.com/dongdongbh/selection-regret} contains: the audit suite (evaluator runner, video
decoding, induced-preference Bradley--Terry aggregation, paired and cluster
bootstraps, and every analysis script, with its tests); the frozen reference ranking with its 10{,}000
bootstrap draws, pairwise ordering probabilities, and rank-exchange matrix;
per-episode scores and raw model output for every evaluator and run; and the
coefficient-level literature table with the unit of analysis and interval
method for each of the 82 coefficients. Raters and sites carry stable
pseudonyms. A \texttt{README} names the script behind each main result, and each
script documents its own command. The report-card script (Section~\ref{sec:discussion}) audits any evaluator's
per-episode scores, and the repository has every evaluator's card.

\paragraph{Reading a card.} The card answers three questions separately:
(i) which policy the evaluator would select now, given by the frozen
full-data pick; (ii) what that choice could cost under the named reference,
given by its frozen-choice regret (read as a preference probability through
$1/(1+e^{-\Delta})$) and by its held-out regret against a random pick; and
(iii) how stable the procedure is under resampling, given by winner
agreement. RoboReward-8B on the matched cohort shows why the three must stay
apart. It picks the reference winner (frozen-choice regret 0.002, so the reference
prefers its winner with probability 0.50). Among the six competitive policies,
its held-out pick gives up 0.136, against 0.252 for a random pick. Its
winner agreement is only 0.419 $[0.07, 0.91]$. The decision is good, the
margin over chance among close candidates is modest, and the procedure is
unstable because the top two policies are close. If sites or raters are
counted equally, the reference target changes while the pick stays the same,
and the pick gives up 0.14 to 0.28, a preference probability of at most 0.57.

\end{document}